\documentclass[letterpaper]{article}
\usepackage{ijcai27}
\usepackage{times}
\usepackage[utf8]{inputenc}
\usepackage[hidelinks]{hyperref}
\usepackage[small]{caption}
\usepackage{graphicx,amsmath,amssymb,booktabs,tikz,stfloats}
\usetikzlibrary{arrows.meta,shapes.geometric}
\newcommand{\addact}{\textsc{add}}
\newcommand{\stopact}{\textsc{stop}}
\newcommand{\clip}{\operatorname{clip}}
\definecolor{bhInk}{HTML}{183047}
\definecolor{bhMuted}{HTML}{475A69}
\definecolor{bhRule}{HTML}{C5D2DD}
\definecolor{bhFog}{HTML}{F3F6F9}
\definecolor{bhBlue}{HTML}{254F7B}
\definecolor{bhBlueWash}{HTML}{EAF2FA}
\definecolor{bhTeal}{HTML}{185C54}
\definecolor{bhTealWash}{HTML}{E9F5F1}
\definecolor{bhOchre}{HTML}{80501B}
\definecolor{bhOchreWash}{HTML}{FBF2E4}
\title{BeyondHit: Training a Reference-Guided Agent for\\Product Grid Advertising with DC-GRPO}
\author{\normalfont\Large Peng~Shi, Shiyu~Tian, Jiajin~He, Tong~Guo, Tianyu~Chang, Shanshan~Li \\[3pt] Zining~Chen, Zixin~Ding, Yafeng~Ma, Qinglin~Lu
\affiliations \large Tencent Inc.}
\hypersetup{
  pdftitle={BeyondHit: Training a Reference-Guided Agent for Product Grid Advertising with DC-GRPO},
  pdfauthor={Peng Shi, Shiyu Tian, Jiajin He, Tong Guo, Tianyu Chang, Shanshan Li, Zining Chen, Zixin Ding, Yafeng Ma, Qinglin Lu}
}

\usepackage{xcolor,array,tabularx,pgfplots}
\pgfplotsset{compat=1.18}
\newcommand{\plotfont}{\small\sffamily}
\pgfplotsset{bh axis/.style={axis lines*=left,tick align=outside,
  axis line style={draw=bhMuted,line width=.5pt},tick style={draw=bhMuted},
  ticklabel style={font=\plotfont,text=bhMuted},label style={font=\plotfont,text=bhInk},
  ymajorgrids,grid style={draw=bhRule!75,line width=.35pt},scaled y ticks=false}}
\newcommand{\tagtext}[1]{\texttt{#1}}
\newcommand{\noneval}{\texttt{\char`\\u65e0}}
\newcolumntype{Y}{>{\raggedright\arraybackslash}X}

\begin{document}
\maketitle

\begin{figure*}[!b]
\centering\makebox[\linewidth][c]{\ignorespaces\input{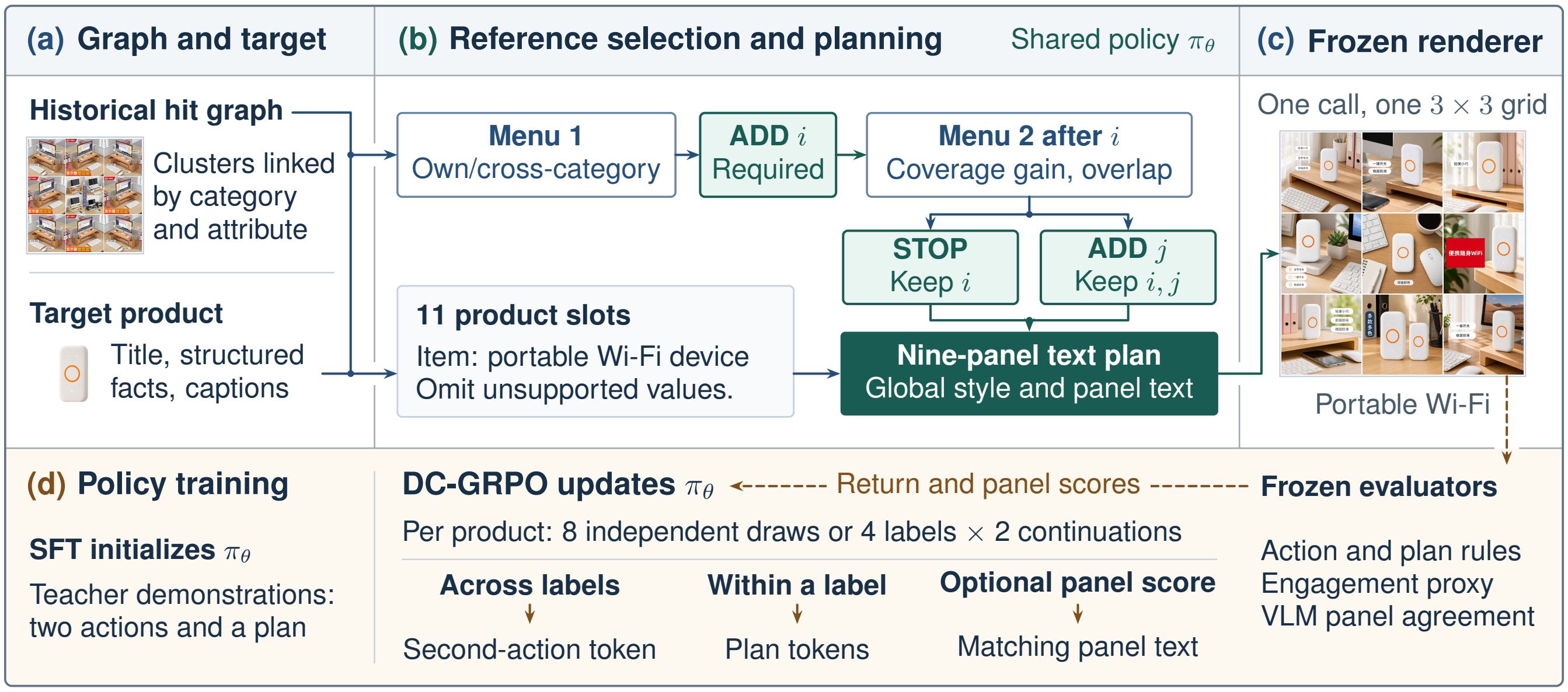}\unskip}\par
\caption{\textbf{How BeyondHit selects references and trains the planner.} The Wi-Fi grid places the target device on a wooden desktop with office props, echoing the staging of the monitor-stand reference. One state-dependent retrieval tool rebuilds the menu after choice $i$; both \stopact{} and \addact{} proceed to planning and rendering. In constructed groups, probed label probabilities weight both return comparisons, and each continuation samples its own first reference.}
\label{fig:system}
\end{figure*}

\begin{abstract}
Commercial product advertising requires many grid layouts for the same item while keeping its claims factual. Historical successful ads (hits) offer reusable creative structure---settings, layouts, and narrative choices---but their product-specific content cannot be reused directly. We present BeyondHit, which organizes historical ads into a graph of clusters linked by shared creative attributes and generates alternative nine-panel ads for a target product. A language policy is the only trained component: it selects a first reference from the graph, reads an updated menu, decides whether to stop or add a second reference, and then writes a grounded nine-panel plan for a frozen renderer. References supply structure; target records supply the factual content. Training this policy from a whole-grid outcome is difficult because one trajectory-level reward covers both a short reference decision and a long plan, and the stop action is too rare to appear in ordinary rollout groups. We therefore introduce distribution-corrected group relative policy optimization (DC-GRPO). Constructed groups cover every legal second-turn label; a selection contrast weights label means by probed policy mass, and a within-label contrast compares the two continuations under each label. These signals are routed to the second-action token and planning tokens, with an optional panel-level term routing each panel's score to the description that specified it. After 50 updates at matched trajectory budgets, DC-GRPO stops after one reference on 47 of 279 validation products, whereas GRPO and a fivefold action-advantage control stop on none. Products that switched to stopping had higher initial reference overlap, and on the nine held-out pairs where the policy stopped while the rule added, one-reference grids covered the selling-point checklist in nine of nine cases versus four of nine two-reference grids. DC-GRPO thus makes the second-turn reference decision learnable with comparable offline return to GRPO.
\end{abstract}

\section{Introduction}
A shopper sees a single thumbnail grid assembled from nine panels. An opening panel introduces the item; the remaining panels can explain its construction, demonstrate its use, or show it in context. A merchant may need several such grids for the same item. The product and its claims should stay recognizable while the setting, camera work, and narrative change; the goal is to produce a valid grid of this kind for a target product. Template assembly offers stable layouts but usually varies only the assets, colors, or copy within a predetermined composition. Planning around a historically strong same-category advertisement (a \emph{hit}) is also limited to creative treatments in that category. A monitor-stand ad can supply the desktop setting for a portable Wi-Fi ad without lending its shelves or specifications, showing that a second reference adds value when it introduces a distinct idea.

We call the agent \emph{BeyondHit} to capture this reuse of historical hits as sources of creative ideas. It organizes historical ads into a graph of clusters linked by shared creative attributes, so a first reference can seed a second-turn menu with cross-category ideas. In Figure~\ref{fig:system}, one language policy---the only trained component---selects a first reference, reads the revised menu, decides whether to stop or add a second reference, and writes a grounded nine-panel plan for a frozen renderer. The renderer and evaluators stay frozen; the learned component is the policy that decides \emph{what to render}. References supply structure; target records supply the factual content.

The training problem arises from this division of labor. One render evaluates a short retrieval decision and a much longer plan together; a useful reference can receive a low return because the plan used it poorly. In addition, the second-turn stop is a rare action: at policy probability about 0.03, eight independent draws omit it about 78\% of the time, so reweighting cannot supply a continuation that was never sampled. Supervised fine-tuning (SFT) teaches the execution protocol. TreeRL and Tree-GRPO organize rollouts as trees~\cite{hou2025treerl,ji2026tree}, while ARPO uses token entropy after tool calls to guide branching~\cite{dong2026arpo}. DC-GRPO instead reserves part of a fixed trajectory budget to cover the second-turn labels---stop or add a menu entry---and computes return contrasts across labels and within each label. Panel-level credit is an optional extension: because the renderer produces the entire grid in one call, one defective panel can make the whole grid unusable; routing each panel's score to the description that specified it focuses the update on weak panels.

In the matched comparison, DC-GRPO stopped on 47 of 279 validation products; both independently sampled controls stopped on none. Products that switched to stopping had greater initial reference overlap on average than those that kept adding. We then evaluate what a second reference changes in the finished grid through a paired rule comparison of selling-point coverage, and audit alternative reference sets and plans.

Our contributions are fourfold. First, we formulate nine-panel advertising as a two-stage reference decision over a graph of historical ad clusters, where each turn's menu is rebuilt from the preceding choice. Second, we introduce DC-GRPO: constructed second-turn groups, policy-mass-weighted label contrasts, and within-label plan contrasts. Third, under one task protocol and matched trajectory budget, we show that independent sampling, even with fivefold action-advantage weighting, does not acquire the single-reference stop, whereas DC-GRPO stops on 47 of 279 validation products and its one-reference grids cover the selling-point checklist more often on the held-out disagreement pairs. Fourth, we introduce panel-level credit that routes a panel's score to the tokens of its description, concentrating the update on weak panels whose failure can make an entire grid unusable.

\section{From the Hit Library to a Planning Environment}
\label{sec:graph}
\subsection{Building the Knowledge Used by the Agent}
The upstream library selects historically strong advertisements and groups grids with similar layout, palette, and visual treatment. A cluster stores examples, a creative summary, and aggregate impressions and clicks. We take these clusters as input and turn their recurring creative choices into retrievable attributes. Of 9,094 source clusters, 2,812 match the target retail format. We count structured fields and use a language model to help induce a controlled vocabulary over a broader pool of 4,148 clusters. We then annotate clusters against that vocabulary, normalize their example instructions, and retain entries with a usable generation specification. The resulting graph contains 2,806 clusters, 239 second-level categories, and 213 attribute values.

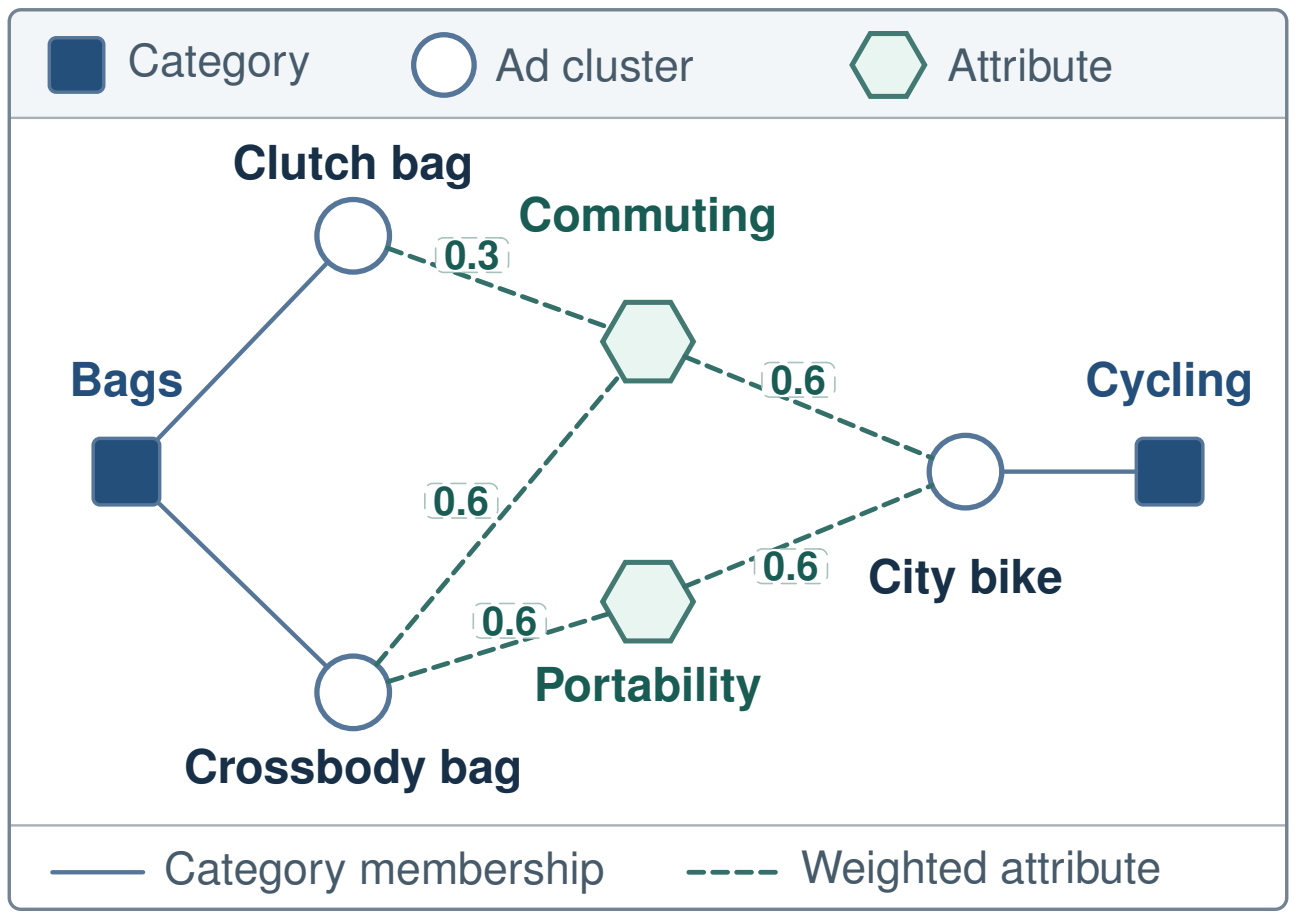
\begin{figure}[t]
\centering\makebox[\linewidth][c]{\ignorespaces\begin{tikzpicture}[
  x=1mm,y=-1mm,font=\sffamily\fontsize{9}{10.5}\selectfont,text=bhInk,
  every node/.style={inner sep=0pt,outer sep=0pt,align=center},
  category/.style={rectangle,rounded corners=1.3pt,draw=bhBlue!78,fill=bhBlue,
    line width=.65pt,minimum width=4.4mm,minimum height=4.4mm},
  cluster/.style={circle,draw=bhBlue!78,fill=white,line width=1.0pt,minimum size=4.8mm},
  attribute/.style={regular polygon,regular polygon sides=6,draw=bhTeal!82,
    fill=bhTealWash,line width=.95pt,minimum size=6.0mm},
  membership/.style={draw=bhBlue!78,line width=.82pt,line cap=round},
  association/.style={draw=bhTeal!88,line width=.9pt,dash pattern=on 2.8pt off 1.7pt,line cap=round},
  edgeweight/.style={rounded corners=1.5pt,fill=white,draw=bhTeal!38,line width=.3pt,
    inner xsep=1.65pt,inner ysep=.5pt,text=bhTeal,
    font=\sffamily\bfseries\fontsize{7.5}{8.5}\selectfont},
  vertex label/.style={font=\sffamily\bfseries\fontsize{8.8}{9.8}\selectfont},
  key/.style={anchor=west,text=bhMuted,font=\sffamily\fontsize{8.4}{9.4}\selectfont}]
\path[use as bounding box] (0,0) rectangle (85,60);
\coordinate (frameNW) at (.25,.25);
\coordinate (frameSE) at (84.75,59.75);
\begin{scope}
  \clip[rounded corners=2.2pt] (frameNW) rectangle (frameSE);
  \fill[bhFog] (frameNW) rectangle (84.75,7.4);
\end{scope}
\draw[bhMuted!48,line width=.45pt] (.25,7.4)--(84.75,7.4);
\draw[bhMuted!48,line width=.45pt] (.25,54.2)--(84.75,54.2);

\node[category,minimum width=3.6mm,minimum height=3.6mm] at (4.7,3.9) {};
\node[key] at (8.1,3.9) {Category};
\node[cluster,minimum size=4.0mm] at (29.0,3.9) {};
\node[key] at (32.4,3.9) {Ad cluster};
\node[attribute,minimum size=4.8mm] at (58.4,3.9) {};
\node[key] at (62.3,3.9) {Attribute};
\draw[membership] (3.1,57.3)--(9.1,57.3);
\node[key] at (10.5,57.3) {Category membership};
\draw[association] (45.2,57.3)--(51.2,57.3);
\node[key] at (52.6,57.3) {Weighted attribute};

\node[category] (K68) at (8.0,30.8) {};
\node[category] (K26) at (77.0,30.8) {};
\node[cluster] (C2131) at (23.0,15.2) {};
\node[cluster] (C2136) at (23.0,45.4) {};
\node[cluster] (C1336) at (63.5,30.8) {};
\node[attribute] (A043) at (42.5,22.2) {};
\node[attribute] (A101) at (42.5,39.4) {};
\draw[membership] (K68)--(C2131) (K68)--(C2136) (K26)--(C1336);
\draw[association] (C2131)--node[edgeweight,pos=.38,above=1.15pt]{0.3} (A043);
\draw[association] (C2136)--node[edgeweight,pos=.5,above left=.2pt]{0.6} (A043);
\draw[association] (C2136)--node[edgeweight,pos=.55,above=1.15pt]{0.6} (A101);
\draw[association] (A043)--node[edgeweight,pos=.46,above=1.15pt]{0.6} (C1336);
\draw[association] (A101)--node[edgeweight,pos=.43,below=1.1pt]{0.6} (C1336);

\node[vertex label,text=bhBlue] at (8.0,25.0) {Bags};
\node[vertex label,text=bhBlue] at (77.0,25.0) {Cycling};
\node[vertex label] at (23.0,10.6) {Clutch bag};
\node[vertex label] at (23.0,50.6) {Crossbody bag};
\node[vertex label] at (63.5,38.0) {City bike};
\node[vertex label,text=bhTeal] at (42.5,14.1) {Commuting};
\node[vertex label,text=bhTeal] at (42.5,45.2) {Portability};

\draw[draw=bhInk!60,line width=.64pt,rounded corners=2.2pt] (frameNW) rectangle (frameSE);
\end{tikzpicture}\unskip}\par
\caption{\textbf{A neighborhood of the historical ad graph.} A bag query reaches the clutch and crossbody clusters by category. If commuting is a query attribute, the bike cluster is also reachable, although the two categories have no direct link. Numbers show stored edge weights.}
\label{fig:graph}
\end{figure}

Each ad cluster belongs to one category and can link to several attribute values (Figure~\ref{fig:graph}). A cluster--attribute edge stores a weight $\omega_{cv}$; two clusters can share an attribute without belonging to the same category. Scene, selling point, audience, and evidence supporting a claim can describe both a product and a reference. Narrative, layout, visual style, and emotion describe the creative alone. A target bag can specify commuting as its use case without specifying a layout: the product queries the graph but is not a stored node. Seven retained clusters have no attribute edges and remain available through their category.

\subsection{Retrieval Changes after the First Choice}
For a product $x$ and a set $S$ of selected clusters, the tool retrieves own-category clusters and clusters of other categories reached through shared attributes. On the second turn it also follows attributes of the first selected reference. It scores a candidate $c$ as
\begin{equation}
\begin{aligned}
 f(c\mid x,S)={}&\sum_{v\in V(x)\cap V(c)} d_v\,\omega_{cv}+0.3h_c\\
 &+0.4\,\mathrm{gain}(c\mid x,S)-0.5\,\mathrm{red}(c,S).
\end{aligned}
\label{eq:menu}
\end{equation}
$V(\cdot)$ is an attribute set; $d_v$ is the type weight times $\log(|\mathcal C|/\deg v)$ for cluster set $\mathcal C$, and $\omega_{cv}$ is the stored edge weight. The hit score $h_c$ ranks smoothed historical click-through rate (CTR) within category, falling back to a global rank in categories with fewer than three clusters. Gain counts target selling points not yet covered that $c$ could express; redundancy is Jaccard overlap with the attributes already selected. The hit term ranks references, and generated grids are scored separately by the offline whole-grid predictor. Menu scoring draws on category and attribute paths together with historical hit ranks.

After scoring, the tool samples up to three own-category and four cross-category entries. It shuffles menu labels with a seed derived from the product, turn, and graph version, and displays only paths to selectable entries. Each entry shows its source, new and redundant attributes, and which of its slots the target could fill. The first menu requires one \addact{}; the second permits \stopact{} or \addact{} with a label. The environment exposes one state-dependent retrieval tool across both turns. The second menu is rebuilt after the first action, and labels such as \texttt{a3} are local to each menu.

\subsection{Borrowing a Treatment without Borrowing Its Facts}
A reference specification records global lighting, palette, layout and narrative order, plus the role and shot of each panel. Eleven named slots separate out product-dependent spans: main item, local part, material or process, variants, accessories, physical state, use, mechanism demonstration, claim text, props, and brand mark. The target-side extractor records where each value came from: title, fact field, or image caption. No evidence means no value. Slot availability appears in the menu for planning; candidate ranking uses the terms in Equation~\ref{eq:menu}.

The planner can reuse a cross-section shot from a mattress advertisement and point it at the cut face of a tea extract. If the target supports no such detail, it can recast the close-up, use a text panel, or use another supported product shot. In the Wi-Fi example, the planner adopts the monitor-stand reference's desktop staging for the target device. The supplementary gallery follows the same Wi-Fi product through three different reference treatments.

\section{From Supervised Execution to DC-GRPO}
\label{sec:training}
\subsection{Teaching an Executable Transaction}
SFT trains the policy on three turns: the first retrieval action, the second action, and the plan. A GPT-family teacher interacts with the retrieval environment. It first chooses from an assigned own- or cross-category source; the tool then supplies a fresh menu. After the teacher's second decision, the tool returns one or two specifications. The teacher writes a global treatment, nine records with function, shot, subject, background, people and text, and an image map citing the target's captions. The renderer receives the resulting plan text; product photos enter through the cited captions.

A demonstration has seven messages and three supervised answers: first action, second action, and plan. System instructions, product facts, and tool observations remain in context and are masked from the cross-entropy loss. Illegal actions and invalid plans are checked, and near-copies are screened out. Of 300 sampled products across 132 categories, 298 yielded 562 usable trajectories (275 own-category and 287 cross-category first choices). The product split yields 517 training and 45 validation trajectories, the latter from 25 products. Qwen3.5-9B is tuned with LoRA~\cite{hu2021lora} (rank 64, scaling parameter 128, learning rate $10^{-4}$) for three epochs and 96 updates. The merged checkpoint initializes RL.

\subsection{The Rendering Budget and the Update}
The renderer generates the entire $1536\times1536$ canvas in one call. For a legal plan, return $R$ combines reference gain, overlap, and a fixed penalty for adding a reference; planning structure and grounding; a whole-grid engagement proxy; and a vision--language model's (VLM's) comparison of the plan with the rendered panels. A malformed plan fails before rendering; service failures are logged separately from policy failures. Reward computation uses whole-grid outcomes and evaluator scores. GRPO compares sampled completions without a learned critic~\cite{shao2024deepseekmath}. With eight independent draws at a fixed state, the rare second-turn stop, whose policy probability is about 0.03, is absent from about 78\% of groups; multiplying the advantage of an action that was never sampled cannot supply a continuation for it. DC-GRPO addresses this coverage limit through the sampling design.

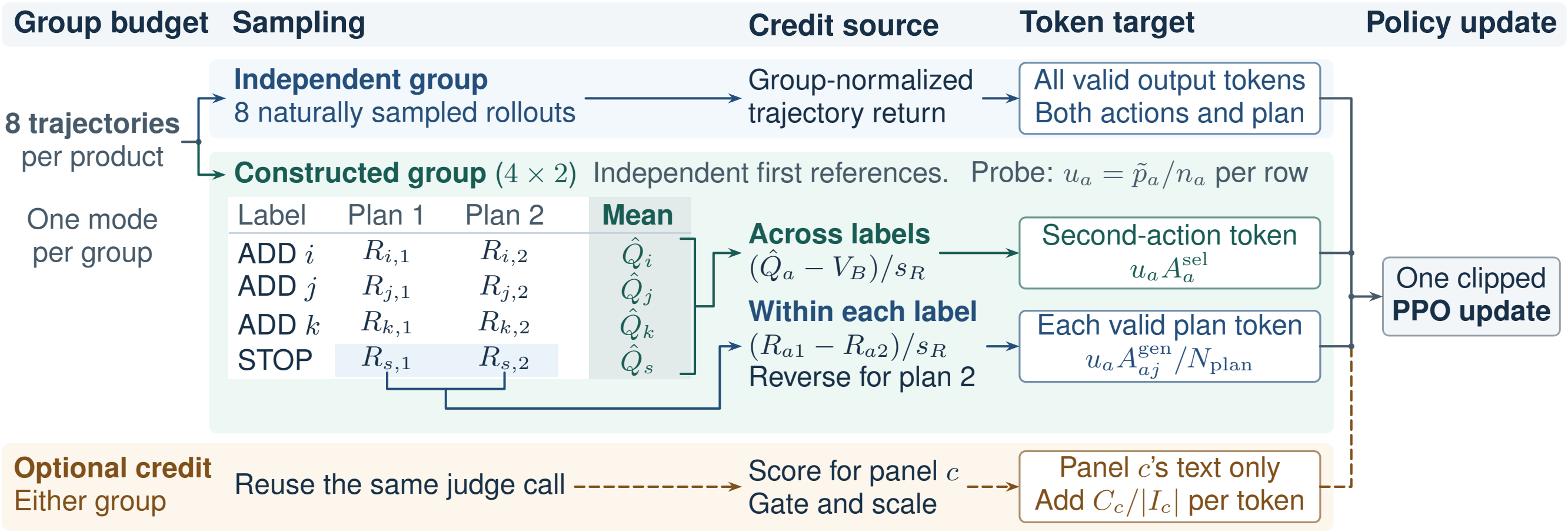
\begin{figure*}[t]
\centering\makebox[\linewidth][c]{\ignorespaces\begin{tikzpicture}[
  x=1cm,y=1cm,font=\sffamily\fontsize{9}{10.5}\selectfont,text=bhInk,
  every node/.style={align=center,inner sep=0pt,outer sep=0pt},
  heading/.style={anchor=west,font=\sffamily\bfseries\fontsize{9.5}{11}\selectfont},
  label/.style={anchor=west,align=left}, muted/.style={label,text=bhMuted},
  wire/.style={draw=#1,line width=.75pt,line join=round,line cap=round},
  flow/.style={wire=#1,-{Stealth[length=1.55mm,width=1.1mm]}},
  optional wire/.style={wire=bhOchre,dash pattern=on 3pt off 1.7pt},
  optional flow/.style={optional wire,-{Stealth[length=1.55mm,width=1.1mm]}},
  target/.style={anchor=west,rounded corners=2pt,draw=#1!64,fill=white,text=#1,
    minimum width=3.38cm,minimum height=8mm,inner xsep=1.5pt,line width=.60pt}]
\path[use as bounding box] (0,0) rectangle (17.65,6.04);
\path[fill=bhFog,rounded corners=2.5pt] (.03,5.50) rectangle (17.62,6.00);
\foreach \xx/\word in {.16/{Group budget},2.62/{Sampling},8.42/{Credit source},
                         11.47/{Token target},15.36/{Policy update}}{
  \node[heading] at (\xx,5.75) {\word};
}
\path[fill=bhBlueWash!55,rounded corners=2.5pt] (2.36,4.47) rectangle (15.00,5.36);
\path[fill=bhTealWash!83,rounded corners=2.5pt] (2.36,1.15) rectangle (15.00,4.32);
\path[fill=bhOchreWash!72,rounded corners=2.5pt] (.03,.055) rectangle (15.00,1.04);

\node[text=bhMuted] (budget) at (1.05,4.43) {\textbf{8 trajectories}\\per product};
\node[text=bhMuted] at (1.05,3.35) {One mode\\per group};
\draw[wire=bhMuted] ([xshift=.6pt]budget.east)--(2.24,4.43);
\fill[bhMuted] (2.24,4.43) circle (.95pt);
\draw[flow=bhBlue] (2.24,4.43)|-(2.55,4.92);
\draw[flow=bhTeal] (2.24,4.43)|-(2.55,4.06);
\node[label,text=bhBlue] (indep) at (2.64,4.92)
  {\textbf{Independent group}\\8 naturally sampled rollouts};
\node[label] (groupreturn) at (8.42,4.92) {Group-normalized\\trajectory return};
\node[target=bhBlue] (all) at (11.47,4.92) {All valid output tokens\\Both actions and plan};
\draw[flow=bhBlue] ([xshift=3pt]indep.east)--([xshift=-2pt]groupreturn.west);
\draw[flow=bhBlue] ([xshift=3pt]groupreturn.east)--(all.west);

\node[label,text=bhTeal] at (2.64,4.06) {\textbf{Constructed group} ($4\times2$)};
\node[muted] at (6.67,4.06) {Independent first references.};
\node[text=bhMuted,anchor=east] at (14.72,4.06) {Probe: $u_a=\tilde p_a/n_a$ per row};
\path[fill=white] (2.58,1.76) rectangle (7.78,3.81);
\path[fill=bhTeal!12] (6.63,1.76) rectangle (7.78,3.81);
\path[fill=bhBlueWash] (3.77,1.79) rectangle (6.28,2.16);
\node[muted] at (2.68,3.61) {Label};
\node[text=bhMuted] at (4.36,3.61) {Plan 1};
\node[text=bhMuted] at (5.68,3.61) {Plan 2};
\node[text=bhTeal] at (7.18,3.61) {\textbf{Mean}};
\draw[bhRule,line width=.55pt] (2.58,3.405)--(7.78,3.405);
\foreach \action/\code/\yy in {ADD $i$/i/3.18,ADD $j$/j/2.78,ADD $k$/k/2.38,STOP/s/1.98}{
  \node[label] at (2.68,\yy) {\action};
  \node (ret-\code-1) at (4.36,\yy) {$R_{\code,1}$};
  \node (ret-\code-2) at (5.68,\yy) {$R_{\code,2}$};
  \node[text=bhTeal] at (7.18,\yy) {$\hat Q_{\code}$};
}

\node[label] (across) at (8.42,3.18) {\textcolor{bhTeal}{\textbf{Across labels}}\\
  $(\hat Q_a-V_B)/s_R$};
\node[label] (within) at (8.42,2.13) {\textcolor{bhBlue}{\textbf{Within each label}}\\
  $(R_{a1}-R_{a2})/s_R$\\Reverse for plan 2};
\node[target=bhTeal] (choice) at (11.47,3.18) {Second-action token\\$u_a A^{\rm sel}_a$};
\node[target=bhBlue] (plan) at (11.47,2.13) {Each valid plan token\\$u_a A^{\rm gen}_{aj}/N_{\rm plan}$};
\draw[wire=bhTeal] (7.66,3.34)--(7.82,3.34)--(7.82,1.82)--(7.66,1.82);
\draw[flow=bhTeal] (7.82,2.58)--(8.03,2.58)|-([xshift=-2pt]across.west);
\draw[flow=bhTeal] ([xshift=3pt]across.east)--(choice.west);
\draw[wire=bhBlue] (ret-s-1.south)--(4.36,1.65)--(5.68,1.65)--(ret-s-2.south);
\draw[flow=bhBlue] (5.02,1.65)--(5.02,1.43)--(8.10,1.43)|-([xshift=-2pt]within.west);
\draw[flow=bhBlue] ([xshift=3pt]within.east)--(plan.west);

\node[label,text=bhOchre] at (.16,.55) {\textbf{Optional credit}\\Either group};
\node[label] (judge) at (2.64,.55) {Reuse the same judge call};
\node[label] (score) at (8.42,.55) {Score for panel $c$\\Gate and scale};
\node[target=bhOchre] (span) at (11.47,.55) {Panel $c$'s text only\\Add $C_c/|I_c|$ per token};
\draw[optional flow] ([xshift=3pt]judge.east)--([xshift=-2pt]score.west);
\draw[optional flow] ([xshift=3pt]score.east)--(span.west);

\draw[wire=bhMuted] (all.east)--(15.20,4.92)--(15.20,2.13)--(plan.east)
                    (choice.east)--(15.20,3.18);
\draw[optional wire] (span.east)--(15.20,.55)--(15.20,2.13);
\foreach \yy in {3.18,2.69,2.13}{\fill[bhMuted] (15.20,\yy) circle (.95pt);}
\node[rounded corners=2pt,draw=bhMuted!58,fill=bhFog,text=bhInk,line width=.55pt,
  minimum width=1.99cm,minimum height=.88cm] (ppo) at (16.55,2.69) {One clipped\\\textbf{PPO update}};
\draw[flow=bhMuted] (15.20,2.69)--(ppo.west);
\end{tikzpicture}\unskip}\par
\caption{\textbf{DC-GRPO: two comparisons from the same returns.} Roughly half the product groups use each sampling mode. In a constructed group, each label's mean return is compared with the policy-weighted baseline $V_B$; the two plans under that label are compared with each other, as shown for \stopact{}. Each continuation samples its own first reference. Dashed paths add optional panel credit before the same update.}
\label{fig:credit}
\end{figure*}

DC-GRPO constructs comparisons at the second decision while keeping natural exploration of complete paths (Figure~\ref{fig:credit}). A hash of product and training step assigns roughly half the product groups to ordinary independent sampling and the rest to constructed sampling. A constructed group instantiates four legal second labels---a stop and three additions when available---with two plan continuations each. Additions cover different available sources, with remaining labels filling vacant places. Each group still schedules eight trajectories. Each trajectory samples its first action independently. Pairs under the same second-turn \emph{label} share that label; their first references, selected clusters, and second-turn menus can differ.

\subsection{Two Comparisons from the Same Returns}
For valid labels $a\in B$, let $R_{aj}$ denote continuation $j$'s return, $n_a$ its label's count, and $\hat Q_a$ their arithmetic mean. Forced sampling allocates two continuations to each represented label, even if the policy rarely chooses it. We use two one-token probes at one trajectory's second-turn menu to estimate label masses $p_a$ for the whole group. These probes supply one group-level probability vector that every trajectory shares, including trajectories with different menus; it therefore approximates each trajectory's own label probability. We normalize over the represented labels $B$ and split each label's mass across its $n_a$ continuations:
\begin{equation}
 \tilde p_a=\frac{p_a}{\sum_{b\in B}p_b},\qquad
 u_a=\frac{\tilde p_a}{n_a},\qquad V_B=\sum_{a\in B}\tilde p_a\hat Q_a .
\label{eq:mass}
\end{equation}
With $s_R$ the unweighted population standard deviation of this product group's returns plus $10^{-6}$, the two contrasts are
\begin{equation}
 A^{\mathrm{sel}}_a=\frac{\hat Q_a-V_B}{s_R},\qquad
 A^{\mathrm{gen}}_{aj}=\frac{R_{aj}-\bar R_{a,-j}}{s_R} .
\label{eq:returns}
\end{equation}
The first asks whether selecting this label was better on average than the policy-weighted alternative. The second compares a continuation with the other return under that label (leave one out); a singleton has zero generation contrast. Summed over the $n_a$ continuations of label $a$, the selection weights give that label a total weight $\tilde p_a$: the selection term carries the policy's own label mass rather than a uniform weight. Because $V_B=\sum_b\tilde p_b\hat Q_b$, the weighted selection contrasts sum to zero, and each within-label contrast has zero expectation under its label; it is therefore a valid control variate for the plan tokens whether or not the paired trajectories share a first reference.

Only the designated second-action token receives $u_aA^{\mathrm{sel}}_a$. Each of the trajectory's $N_{\rm plan}$ valid planning tokens receives $u_aA^{\mathrm{gen}}_{aj}/N_{\rm plan}$. The constructed first action has no base policy-gradient credit. The independent groups still train the entire path: their group-normalized return is spread over valid output tokens, including the first action. Zero total probe mass falls back to a uniform distribution on $B$; an unusable branching session falls back to independent sampling. The correction enters only through $u_a$. The supplement gives a worked two-continuation example.

\subsection{Panel-Level Credit for Weak Panels}
Panel-level credit targets the weakest panels, which determine whether a single whole-grid render is usable. The VLM first describes the rendered panels without seeing the plan, then compares these observations with the requested fields. For panel score $s_c\in[0,100]$, use the preceding moving mean $b$ and scale $d$ to form $z_c=(s_c-b)/d$. The optional local credit and its destination are
\begin{equation}
\begin{aligned}
 C_c &= w\,\mathbf{1}_{|z_c|>g}\,\clip(z_c,-3,3),\\
 A_t &\leftarrow A_t+C_c/|I_c|,\qquad t\in I_c,
\end{aligned}
\label{eq:local}
\end{equation}
where $I_c$ is the nonempty token span for that panel's description. Averaging over the span keeps a panel's total credit independent of description length. A weak panel's score is thus applied to the description that specified that panel. Unreliable span alignment or fewer than three valid panels disables routing. The gate uses $g=1.5$ and the moving statistics update after the batch (decay 0.99). This reuses an existing judge call. Panel credit enters token advantages only, leaving the scalar reward unchanged; $w$ and $u_a$ act independently.

Base and local advantages enter one clipped PPO update~\cite{schulman2017ppo}. Its ratio uses current and trainer-recomputed old token probabilities in each trajectory's actual context. Policy terms sum over valid tokens within a trajectory; a separate sampled KL penalty to the frozen SFT policy averages over its valid tokens, including the first action in constructed groups. Both average over trajectories. Tool observations and padding are masked.

\section{System Evaluation}
\label{sec:experiments}
The RL corpus contains 2,580 training and 279 validation products, split by product identifier. None of the 279 appears in SFT training; 25 also serve as SFT validation products. Each of 50 updates schedules 16 products with eight trajectories each: 6,400 planned trajectories per arm.

\subsection{Execution and Candidate Coverage}
Replaying the first-turn tool on 279 validation products yields 803 own-category and 1,116 cross-category entries. Every menu offers a cross-category option; nine have no own-category option. Greedy SFT decoding produced legal actions and a valid plan on all 45 validation trajectories and matched the teacher's first choice on 21. On the three teacher-stop cases, it chose \addact{}.

\subsection{A Matched Comparison of Reference Decisions}
\label{sec:matched}
We compare independent GRPO (A), independent sampling with fivefold action-advantage weighting (B), and DC-GRPO (C). All three start from the same SFT checkpoint and use the same task protocol, renderer settings, recorded reward settings, and planned trajectory count. The reward includes a rule-based stopping score and a penalty for attribute overlap when adding a reference; panel credit is off. Each method has one training run; B and C share a software build, and A is the original GRPO run from an earlier build. We decode the same 279 validation products greedily, without forced actions.

\begin{table}[t]
\centering\small
\setlength{\tabcolsep}{3.5pt}
\begin{tabular}{@{}lrrr@{}}
\toprule
Readout & A: GRPO & B: $5\times$ & C: DC-GRPO\\
\midrule
\multicolumn{4}{@{}l}{\textit{All 279 validation products}}\\
Mean return & 0.05294 & 0.07212 & 0.05728\\
Stop after one reference & 0 & 0 & \textbf{47}\\
Mean references per product & 2.00 & 2.00 & 1.83\\
Failures (service) & 7 (6) & 2 (0) & 5 (3)\\
\midrule
\multicolumn{4}{@{}l}{\textit{Same 265 products jointly scorable in all arms}}\\
Plan--image error $\downarrow$ & 0.12531 & 0.11081 & 0.11717\\
Click-model score $\uparrow$ & 0.53766 & 0.54187 & 0.50764\\
\bottomrule
\end{tabular}
\caption{Matched comparison after 50 updates. Mean return includes failed rows. The bottom block uses raw automated scores for products with a successful grid and both scores in every arm. Click-model scores come from a frozen offline predictor.}
\label{tab:matched}
\end{table}

\paragraph{Return differences across arms}
In Table~\ref{tab:matched}, the C--A mean return difference is $+0.00434$ (95\% paired-product bootstrap interval $[-0.01146,0.01991]$) over all 279 products and $-0.00063$ on the 267 products successful in both arms. B has the highest mean return (0.07212) and the fewest failures at update 50; its curve stays below A from updates 10 to 40 (Supplementary Section~F) and, like A, it stops on no product. DC-GRPO therefore matches GRPO in return while differing from it in the second-turn decision. On the 265 products jointly scorable in all arms, C has lower plan--image error than A (0.11717 vs.\ 0.12531). The offline click-model score provides an auxiliary automated readout; we base the grid-level comparison on the paired human review in Section~\ref{sec:selling-point-coverage}.

Supplementary Section~G reports a separate 500-update run with panel credit enabled as a long-horizon stability check.

\paragraph{The stopping decision}
From initialization to update~50 in C, 46 products switched from adding to stopping, none switched in the opposite direction, and one stopped at both checkpoints. At initialization, the first two selected references overlapped more for the 46 switchers than for the 232 products that kept adding (mean attribute Jaccard 0.229 vs.\ 0.133). This is the state in which the reward's stopping heuristic favors \stopact{}: when the target's selling points are already covered, a second reference adds overlap rather than new content. The learned switching criterion thus tracks the same state signal as the heuristic, and Section~\ref{sec:selling-point-coverage} compares the two where they disagree. Products that stop still receive a plan and a rendered grid.

\subsection{Second-Reference Decisions and Selling-Point Coverage}
\label{sec:selling-point-coverage}
We next examine the grid-level difference between stopping after the first reference and adding a second. We compared the frozen policy at update~50 with a rule on the same second-turn menu. Both conditions used the highest-ranked non-stop candidate when adding; they differed in the stop/add decision. The rule scores the fraction of target selling points newly covered minus the candidate's attribute Jaccard overlap with the first reference. These are the same two quantities as the reward's turn-two heuristic; the comparison asks whether the learned criterion matches that heuristic on held-out menus. We matched the policy's addition count on 40 development products, then froze the cutoff. Paired grids used the same first reference, planner, renderer and rendering seed.

The decisions differed on 13 of 200 held-out products. Both plans failed the pre-render check for one, leaving 12 disagreement pairs for blind review. The three review forms agreed on every grid's coverage of the product's listed selling points. Where the policy stopped and the rule added, all nine one-reference grids covered the checklist, compared with four of nine two-reference grids. In the three reverse disagreements, both grids covered it for one product and neither did for the other two. In these disagreements, stopping preserves checklist coverage while the added reference does not add coverage. The review covers these 12 rendered disagreement pairs (protocol: Supplementary Section~E).

\subsection{Alternative Plans for One Product}
\label{sec:alternatives}
\begin{figure*}[t]
\centering
\setlength{\fboxsep}{1.2pt}
\begin{tabular}{@{}c@{\hspace{.023\textwidth}}c@{\hspace{.023\textwidth}}c@{}}
{\small\sffamily\bfseries\color{bhTeal}(a) Person using the product} &
{\small\sffamily\bfseries\color{bhTeal}(b) Context of use} &
{\small\sffamily\bfseries\color{bhTeal}(c) Product close-ups}\\[2pt]
\fcolorbox{bhRule}{white}{\includegraphics[width=.299\textwidth]{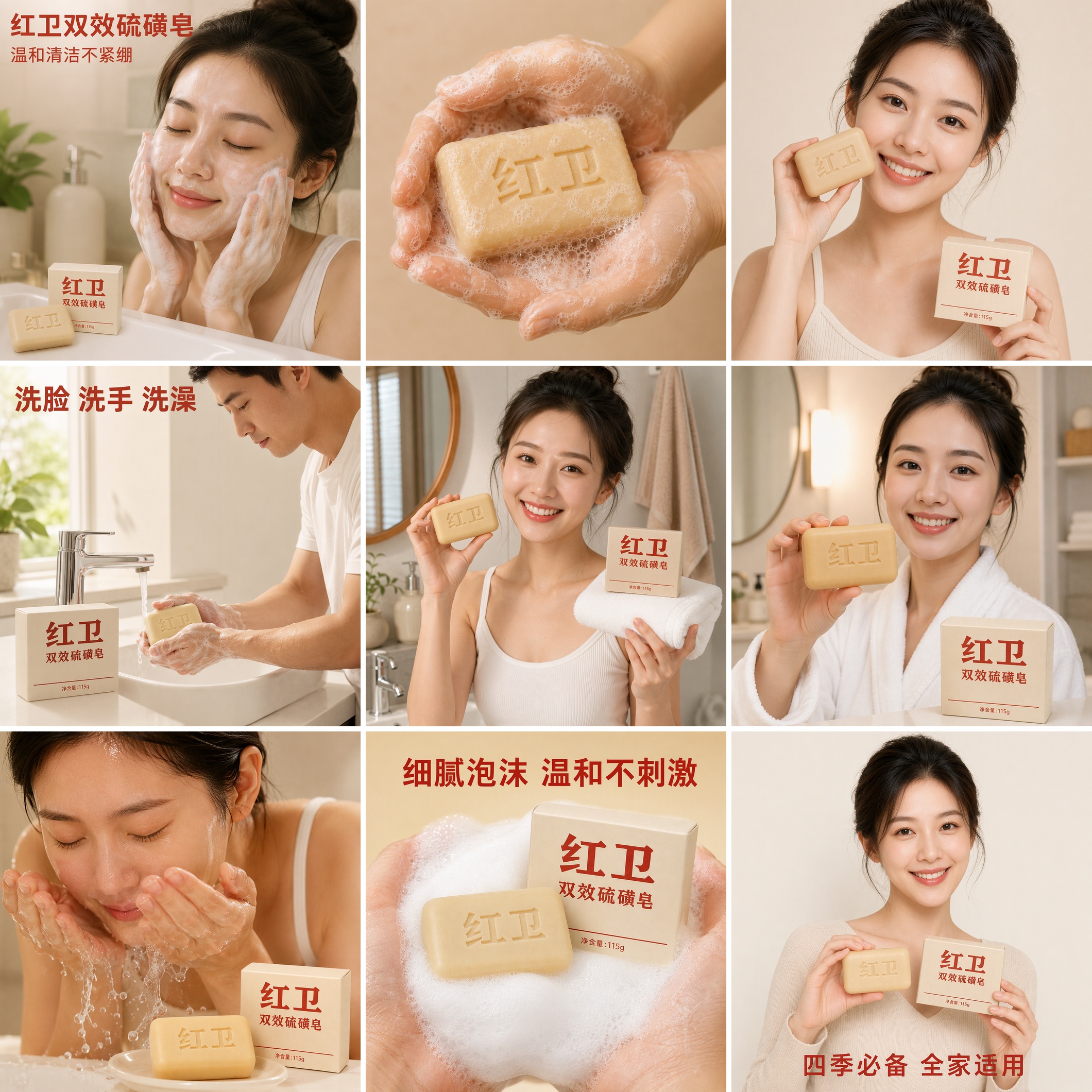}} &
\fcolorbox{bhRule}{white}{\includegraphics[width=.299\textwidth]{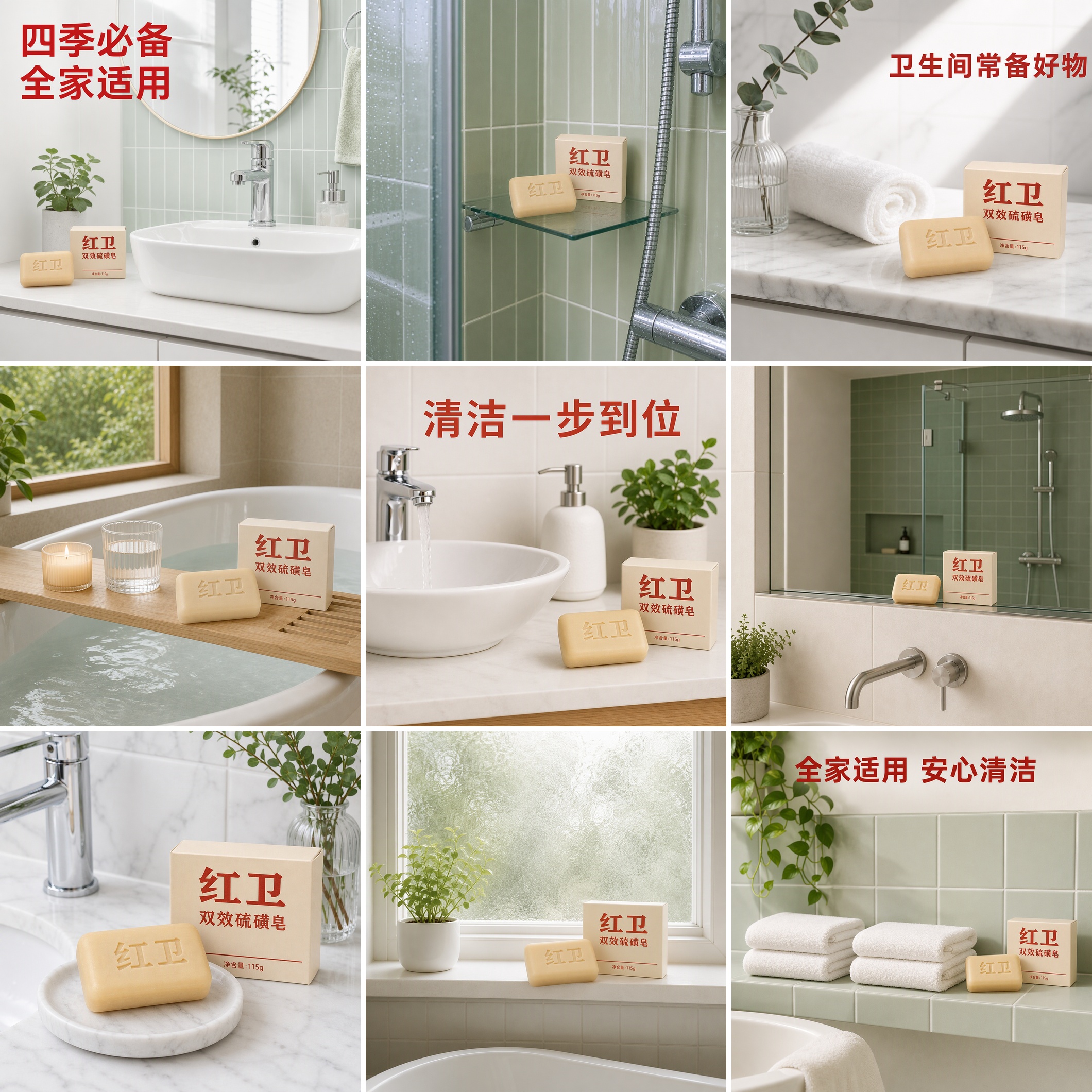}} &
\fcolorbox{bhRule}{white}{\includegraphics[width=.299\textwidth]{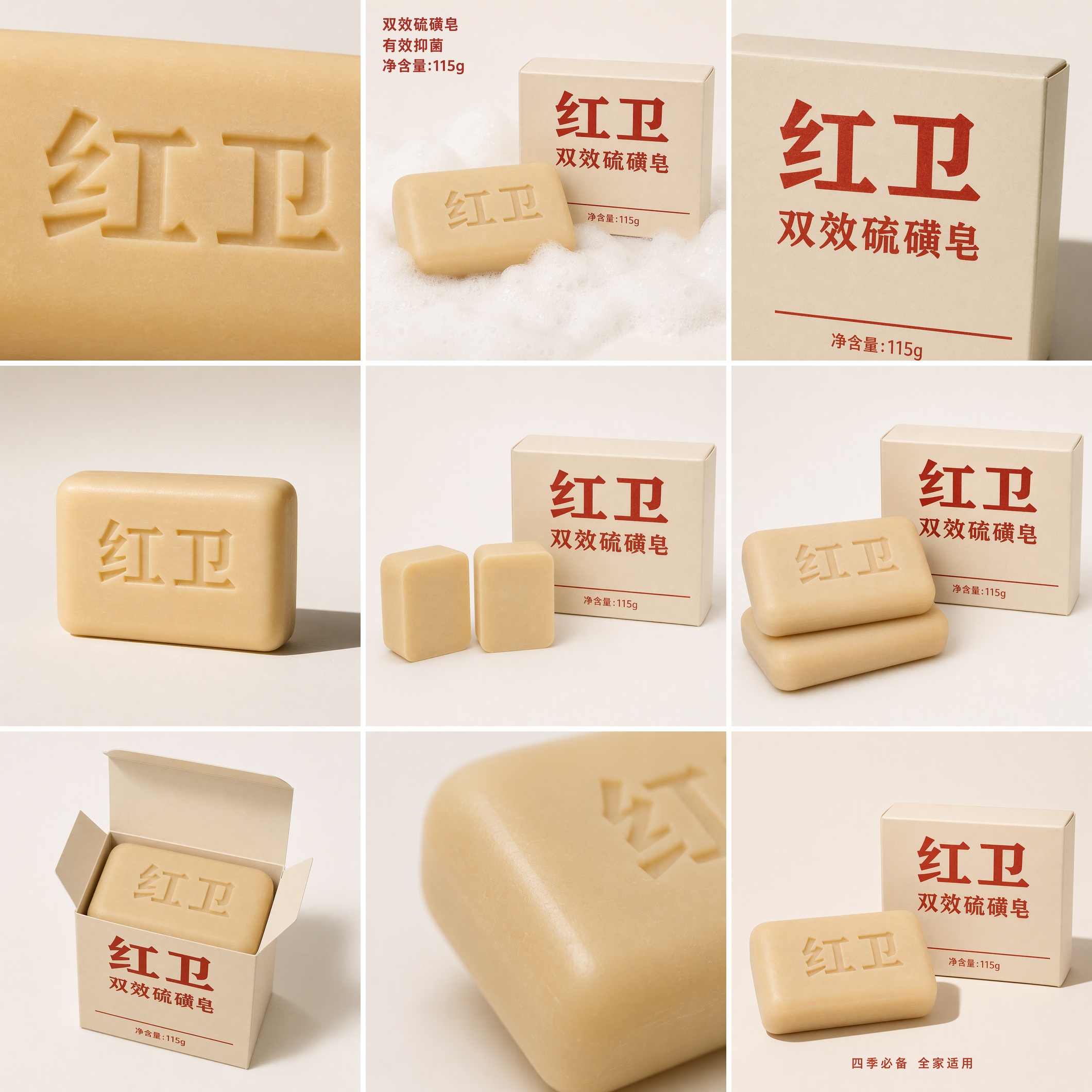}}
\end{tabular}
\caption{\textbf{Same product, three creative treatments.} These original grids place the same soap in a demonstration, a use setting, or a sequence of close-ups. They are selected examples of distinct creative treatments for the same product.}
\label{fig:gallery}
\end{figure*}

At training updates 41--50, C logs 160 groups: 83 constructed and 77 sampled independently. We compare the 77 naturally sampled groups, matching C's groups to A by product and update. In each matched group, eight attempts are compared. Two attempts count as alternatives if they use different unordered reference sets, have different plan text, and record distinct output paths for successfully rendered and scored grids. Independent GRPO meets this test in 67 groups and DC-GRPO in 53. The difference is consistent with DC-GRPO's higher stopping rate: stopping after one reference removes the second reference that would otherwise generate distinct unordered sets. The audit covers naturally sampled groups from updates 41--50; Supplementary Section~F gives the full audit. Figure~\ref{fig:gallery} illustrates creative differences in separately selected examples.

\section{Related Work}
\paragraph{Commercial creative generation.}
CAIG aligns advertising prompts with click-derived preferences~\cite{chen2025caig}. AutoPP replaces individual poster elements to obtain online CTR comparisons~\cite{fan2026autopp}, whereas ECC uses click preferences to refine selected attributes of an existing ad~\cite{zhang2026ecc}. InnoAds-Composer conditions poster synthesis on subject, glyph and style, and CommerceGen-Studio conditions main-image generation on product images, trademarks and layouts~\cite{qin2026innoads,xu2026commercegen}. BeyondHit draws creative structure from historical ads and binds it to target facts in a text plan for an entire grid, using an offline reward model to score generated grids.

\paragraph{Retrieval before rendering.}
A grid-collage agent uses an optional supplied reference image~\cite{luo2026gridcollage}; CAL-RAG retrieves layout exemplars for structured element placement~\cite{forouzandehmehr2025calrag}. Gen-Searcher gathers text and image evidence through multi-hop search~\cite{feng2026gensearcher}; AdProducer uses web and image search to plan storyboards, with storyboard- and video-level rewards during training~\cite{li2026adproducer}. BeyondHit instead exposes a fixed library of advertising clusters through one state-dependent tool. The policy selects its first reference, then decides from an updated menu whether to use a second. The menu's relevance--redundancy trade-off follows a familiar retrieval principle~\cite{carbonell1998mmr}.

\paragraph{Learning tool decisions and planning text.}
Search-R1 masks retrieved text while training multi-turn search on answer outcomes~\cite{jin2025searchr1}. DDPO optimizes the denoising policy directly~\cite{black2024ddpo}; here the renderer is frozen. TreeRL and Tree-GRPO use tree-structured rollouts, and ARPO adapts branching to entropy after tool calls~\cite{hou2025treerl,ji2026tree,dong2026arpo}. DC-GRPO instead allocates fixed-size groups to explicit second-decision labels and uses probed label mass to weight their continuations, without requiring identical first choices. Expected policy gradients motivate action-integrated weighting~\cite{ciosek2018expected}.

Fine-grained reward models score text segments, segment-level methods estimate advantages at an intermediate granularity, and sub-outcome signals separate evidence retrieval from answer correctness~\cite{wu2023fine,guo2025spo,liu2026gca}. EAGLE-GRPO infers prompt-element credit from image-level rewards~\cite{chen2026eagle}; here feedback on an observed panel is routed to the description that requested that panel, separately from the comparison of retrieval choices.

\section{Scope and Conclusion}
\paragraph{Scope.}
Our evidence covers one 9B policy family, one nine-panel advertising format, and in-house data, rendering, and judging services. Product appearance reaches the planner through captions, and the frozen renderer composes adjacent panels separately. Evaluation uses offline composite return, a frozen whole-grid predictor, plan--image alignment, and a paired human review of rendered grids. The matched comparison evaluates DC-GRPO as a package, combining constructed sampling with its advantage assignment.

\paragraph{Conclusion.}
BeyondHit reuses creative structure from historical advertisements while keeping the renderer frozen. In the matched 50-update comparison, DC-GRPO stopped after one reference on 47 of 279 validation products; both independent-sampling controls stopped on none, including a fivefold action-advantage control whose offline return was higher. Products that switched to stopping had higher initial reference overlap, and on the held-out disagreement pairs one-reference grids covered the selling-point checklist in nine of nine pairs versus four of nine two-reference grids. Panel-level credit carries this targeted quality signal to the weakest panel descriptions, addressing the rework risk of one defective panel in a whole-grid render. DC-GRPO thus makes the second-turn reference decision learnable at a matched trajectory budget.

\section*{Ethical Statement}
BeyondHit generates persuasive advertising, so its main risks are unsupported product claims and copying from historical ads. The design addresses both: factual content comes only from the target product's records, each slot value keeps its source, and a slot without evidence stays empty (Section~\ref{sec:graph}); references contribute layout, staging and narrative, and the reward penalizes copying from them. Historical performance enters only as cluster-level aggregate impressions and clicks. Generated grids pass through the advertiser's standard review of claims, brand marks and image rights before publication.

\section*{Use of AI}
GPT-family language models, including GPT-5.6-Sol, assisted vocabulary induction, slot extraction, and demonstration generation (Sections~\ref{sec:graph}--\ref{sec:training}), with GPT-5.6-Sol supplying teacher trajectories; Qwen3.5-9B is the policy under study. The system outputs in the figures are previously generated project grids. Evaluation used a frozen whole-grid predictor and a VLM for panel agreement. AI coding and typesetting assistants were used to help prepare the manuscript and analysis code for Section~\ref{sec:experiments} and the supplementary analyses. Counts were checked against the archived product, rollout, and rendering records; the plots use those numerical records. 
\bibliographystyle{named}
\bibliography{references}

\clearpage
\noindent\textbf{Technical supplement.} A reference can supply a narrative, a setting, or just a palette. The protocols below follow those choices from the retrieval menu to the rendered grid.
\appendix

\section{Preparing and Retrieving References}
A reference is a cluster of historical $3\times3$ advertising grids that share a creative treatment. Its examples describe how a grid was staged; aggregate impressions and clicks describe its history. BeyondHit starts with already clustered creatives, uses a reference for creative structure, and draws product facts from target records. Of 9,094 source clusters, 2,812 matched the target retail format. After excluding entries without a usable generation specification, the retrieval graph contained 2,806 clusters in 239 second-level categories. Seven clusters had a specification but no attribute edges; they remained reachable by category.

\paragraph{Building the vocabulary.}
Vocabulary induction used a broader pool of 4,148 retail and livestream clusters. Structured narrative, layout and color fields were counted across the pool; free-text summaries were sampled by category to identify recurring concepts. Emotion terms came from the source vocabulary after removing uninformative values. A language model assisted induction and annotation; alias merging and rule-based cleaning reduced 374 terms to 213. Only after fixing this vocabulary were individual clusters tagged. Table~\ref{tab:vocab} gives its final sizes. Products enter as queries rather than preassigned clusters. Their scene and selling-point tags are selected by meaning from the same vocabulary; audience and proof tags use rules on structured facts.

\begin{table}[ht]
\centering\small
\begin{tabular}{@{}lr@{\qquad}lr@{}}
\toprule
\multicolumn{2}{@{}l}{Product and cluster} & \multicolumn{2}{l@{}}{Cluster only}\\
\midrule
Scene & 60 & Narrative & 17\\
Selling point & 48 & Layout & 17\\
Audience & 23 & Visual style & 19\\
Proof & 11 & Emotion & 18\\
\bottomrule
\end{tabular}
\caption{Number of distinct values per attribute type. Scene denotes the context of use; proof denotes the kind of support given for a claim.}
\label{tab:vocab}
\end{table}

\paragraph{Separating structure from facts.}
Each reference example is rewritten as a global specification and nine panel records. Product-specific descriptions are replaced by named slots; their original values are stored separately. The eleven slots are: main product (including appearance), local part, material or process, specification variants, accessories or set, physical form or state, use, effect or mechanism demonstration, claim text, staging props, and brand mark. Shot, lighting, palette, layout and narrative order remain free text. A planner can borrow the close-up of a mattress cross-section, for example, without inheriting its latex: the target must supply the part actually shown.

For each target, the extractor records a value and its evidence: the title, original selling-point or scene text, a named fact field, or a numbered product-photo caption such as \tagtext{img\_2}. An unsupported value is recorded as the Chinese literal meaning ``none'' (JSON escape \noneval), without a source. This is different from \tagtext{none} in the plan's image map, which means that a panel names no target image. A missing target slot calls for one of four instructions: \tagtext{RECAST\_LOCAL} substitutes a supported detail of the same kind; \tagtext{TO\_TEXT} makes a selling-point text panel; \tagtext{TO\_PRODUCT} uses a plain product shot; \tagtext{DROP\_CELL} replaces the borrowed idea with the target's own material. All four instructions retain the panel. Fillable slots are shown as planning context; candidate eligibility and ranking follow the menu scoring rule.

\paragraph{Constructing a menu.}
Let $x$ be the product, $S$ the references already selected, $A(c)$ a cluster's attributes, and $A(S)$ their union over $S$. The following pseudocode builds the experimental menu from category and attribute paths.
\begin{enumerate}
\item $U\gets A(x)\cup A(S)$; $O\gets$ clusters in $x$'s category; $C\gets$ other-category clusters reached through $U$.
\item Exclude $S$ and the product's own cluster, if known. Score each remaining entry and retain its paths.
\item Seed the sampler by product, turn and graph version. Draw up to 3 from $O$ and 4 from $C$ by softmax score ($T=0.3$); merge duplicates.
\item Annotate paths, new and repeated attributes, selling-point coverage and fillable slots; shuffle and relabel from \tagtext{a1}. Add \textsc{stop} only on turn two.
\item \textbf{Return} the menu, legality mask and menu-induced subgraph (up to four high-IDF attributes per cluster).
\end{enumerate}
At turn one $S$ is empty. At turn two the first cluster can supply a seed absent from the product. Above the 95th percentile of attribute degree, lookup retains the top 50 incident clusters by edge weight times historical hit strength. For ranking, sum the shared product--cluster attribute weights (type weight times inverse document frequency times edge weight); add $0.3$ times historical hit rank and $0.4$ times the count of newly covered target selling points; subtract $0.5$ times the Jaccard overlap with $A(S)$. The seed fixes the draw for a given input; a different first choice yields a different second-turn menu.

\section{What a Demonstration Supervises}
A teacher first selects an eligible same- or cross-category entry, interacts with the real tool, then decides whether to add another reference. It reads the selected specifications before writing the plan. Of 300 sampled products across 132 categories, 298 yielded 562 usable demonstrations: 275 started in-category and 287 cross-category. The product-level split gave 517 training and 45 validation trajectories, the latter covering 25 products. The teacher chose \textsc{stop} in 59 of the 562 demonstrations. These demonstrations record legal protocol execution.

\paragraph{One seven-message trace.}
The following is an abridged translation of a spring-pillow demonstration. Action strings and panel/image identifiers are literal; descriptions and JSON field names are translated.
\begin{enumerate}
\item \textbf{System:} State the output grammar, first-turn \textsc{add} requirement, two-reference limit and slot rules.
\item \textbf{User:} Supply target facts, usable image captions, product slots and the first candidate menu with its subgraph.
\item \textbf{Assistant:} \tagtext{<act>ADD a3</act>}.
\item \textbf{Tool:} Return the updated menu. The chosen reference covers breathability; the tool still lists antibacterial protection and ease of cleaning as uncovered. One addition remains available.
\item \textbf{Assistant:} \tagtext{<act>STOP</act>}.
\item \textbf{Tool:} Return the selected reference's global treatment and panel descriptions. Here it uses a central image surrounded by supporting panels.
\item \textbf{Assistant:} Write \tagtext{<example>} followed by a JSON object and the closing \tagtext{</example>}. The object contains a global block, \tagtext{G1} through \tagtext{G9}, and an image map keyed by the same nine labels. Each panel has function, shot, subject, background, people and text fields. Here \tagtext{G1} requests an eye-level macro view of the pillow's spring structure against a pale-blue background, with no person; its image-map entry is \tagtext{"G1": "img\_4"}.
\end{enumerate}
The message mask is $m=[0\;0\;1\;0\;1\;0\;1]$. Token-level cross-entropy averages over the three assistant responses and their end tokens. The model attends to the masked context. The second menu is built before the decision. STOP removes the second reference's detailed specification from the plan context; planning and rendering still proceed. The renderer receives the plan text; image-map entries refer to target captions.

\begin{table}[ht]
\centering\small
\setlength{\tabcolsep}{3pt}
\begin{tabularx}{\columnwidth}{@{}Yrr@{}}
\toprule
Greedy chain check & Policy & Teacher\\
\midrule
Legal first action & 45/45 & ---\\
Legal second action & 45/45 & ---\\
Same first reference as teacher & 21/45 & ---\\
Same second menu label as teacher & 16/45 & ---\\
Teacher stops recovered & 0/3 & ---\\
Plan passes format gate & 45/45 & 45/45\\
Fillable slots matched in text & 265/344 & 280/339\\
\bottomrule
\end{tabularx}
\caption{Closed-loop SFT validation. The second menu is rebuilt from the policy's own first action; menu labels are local to each validation menu.}
\label{tab:sft}
\end{table}

After three epochs (96 updates) of LoRA tuning of Qwen3.5-9B, all 45 validation trajectories had two legal actions and a plan that passed the format gate (Table~\ref{tab:sft}). On the three teacher-stop cases, the policy chose to add. The slot readout looks for a prefix of the target slot value in the plan. Its denominator counts slots required by the selected references for which the target has a value; policy and teacher selections can therefore give different denominators. The format gate and text match evaluate the plan; rendered output is evaluated separately.

\section{A Worked DC-GRPO Update}
A training step schedules 16 products with eight trajectories each. Independent groups sample both actions and a plan. In a constructed group the first actions are still sampled separately. The group coordinates only the \emph{second action label}: when available, one stop and three additions with two continuations each. Thus two trajectories under one label can have different first references, different second menus, and different selected clusters; the pair shares a menu label, not a prefix. Assigning about half the product groups to each scheme matches the planned trajectory count.

\paragraph{Between and within labels.}
For each represented label $a\in B$, $n_a$ is its trajectory count, $R_{aj}$ a trajectory's return and $Q_a$ the arithmetic mean of its returns. Two one-token probes at one trajectory's second-turn menu estimate a single vector of old-policy label masses $p_a$ for the group. Every trajectory uses that vector, even when its own menu differs. We normalize over the represented labels $B$ and split each label's mass across its $n_a$ continuations:
\begin{equation}
 \tilde p_a=\frac{p_a}{\sum_{b\in B}p_b},\qquad u_a=\frac{\tilde p_a}{n_a},\qquad V=\sum_{a\in B}\tilde p_a Q_a .
\end{equation}
If total measured mass is zero, use uniform mass over represented labels; when a branching session cannot be formed, sample independently. Let $s$ be the unweighted population standard deviation of all returns for this product plus $10^{-6}$. The two contrasts are
\begin{equation}
 A_a^{\rm sel}=\frac{Q_a-V}{s},\qquad A_{aj}^{\rm gen}=\frac{R_{aj}-\bar R_{a,-j}}{s},
\end{equation}
where $\bar R_{a,-j}$ excludes continuation $j$. For a singleton use $A_{a1}^{\rm gen}=0$; the label can still receive selection credit.

\paragraph{Example: one label, two continuations.}
Consider an illustrative pair of returns, $.72$ and $.68$. Then $Q_a=.70$. In units of $s$, the two generation contrasts have numerators $+.04$ and $-.04$: each is compared with the other return under the same label. For a normalized label mass of $.20$, each trajectory has $u_a=.10$. Its second decision token thus receives $.10(.70-V)/s$ in both trajectories. Across all planning tokens, the two trajectories receive base totals of $+.004/s$ and $-.004/s$, respectively. A strong label mean and a negative within-label contrast can occur together: the contrast compares returns under the label.

\paragraph{From contrasts to the loss.}
Only the designated second-action token gets $u_a A_a^{\rm sel}$; a valid planning token gets $u_a A_{aj}^{\rm gen}/N_{aj}$, where $N_{aj}$ counts valid plan tokens. All other positions in the constructed trajectory get zero base advantage. The loss uses $u_a$ only through these designated token advantages. In an independent trajectory, the group-normalized return is spread evenly over valid output tokens, including the first decision. In both cases tool observations and padding stay masked.

\paragraph{Adding a panel score.}
The alignment judge describes the rendered panels before seeing the requested plan, then compares observations with the plan and returns panel scores $s_c$ on a 0--100 scale. This routing targets weak panels, whose failure can make a whole grid unusable: the score goes to the description that specified the panel. Using the previous running mean $b$ and scale $d$, let $z_c=(s_c-b)/d$. Add the following total only to the matching panel span, dividing it evenly among that span's valid planning tokens:
\begin{equation}
 C_c=w\,\mathbf{1}\{|z_c|>1.5\}\,\operatorname{clip}(z_c,-3,3).
\end{equation}
The mean and scale start at 91.5 and 8.0 and update \emph{after} the batch with EMA decay 0.99. The long run enabled $w=0.1$. $C_c$ is added after the trajectory's base advantage, and $u_a$ and $w$ act independently. The alignment code clips spans at truncation and skips unreliable mappings. Averaging over a panel's span keeps its total credit independent of description length, and the existing judge call supplies the score.

The combined token advantage enters a clipped PPO surrogate. Its ratio uses the sampled token in its own context, under the current and trainer-recomputed old policies; probe masses enter only through $u_a$. The policy-gradient loss \emph{sums} masked token terms per trajectory, then averages over trajectories. A separate sampled KL penalty to the frozen SFT policy \emph{averages} over valid tokens per trajectory, then over trajectories. It includes the first action even in a constructed trajectory where that action receives zero base advantage.

\section{Engineering Measurements and Limits}
\paragraph{Resolution and judge variability.}
Six plans, one per product, were rendered at three canvas sizes using the same plan and seed within each comparison; the diagnostic prioritized plans previously flagged for factual errors. Table~\ref{tab:latency} separates rendering time from the two-call alignment judge. The mean field score was 89.5 at $1{,}024^2$, 91.0 at $1{,}536^2$, and 90.8 at $2{,}048^2$. Rescoring byte-identical images in three to four paired checks varied by about $\pm2.3$ points at $1024^2$ and $\pm0.5$ points at $1536^2$, which motivated the $1536^2$ canvas (512 pixels per panel side).

\begin{table}[ht]
\centering\small
\begin{tabular}{@{}lrrr@{}}
\toprule
Canvas side (pixels) & 1,024 & 1,536 & 2,048\\
\midrule
Renderer (s/grid) & 6.9 & 16.5 & 35.1\\
Alignment judge (s/grid) & 27.3 & 30.2 & 34.9\\
\bottomrule
\end{tabular}
\caption{Mean service latencies per grid for the same six plans.}
\label{tab:latency}
\end{table}

\paragraph{What a leakage alarm detects.}
A substring check flagged a reference product even when the planner wrote ``do not draw the memory-foam pillow.'' The revised check considers picture-describing fields, scopes negation to its clause, and discounts category names and wording supported by the target itself. On replay of the 309 previously flagged trajectories, the revised rule flagged zero; this replay measures alarm clearance on the previously flagged set.

\begin{figure*}[t]
\centering
\setlength{\fboxsep}{1.2pt}
\begin{tabular}{@{}c@{\hspace{.018\textwidth}}c@{\hspace{.018\textwidth}}c@{}}
{\small\sffamily\bfseries\color{bhTeal}(a) Dense narrative} &
{\small\sffamily\bfseries\color{bhTeal}(b) Desktop staging} &
{\small\sffamily\bfseries\color{bhTeal}(c) Blue--violet palette}\\[3pt]
\multicolumn{3}{@{}l@{}}{\colorbox{bhBlue!9}{\makebox[.974\textwidth][l]{\strut\small\sffamily\bfseries\color{bhBlue}\enspace Historical references}}}\\[2pt]
\fcolorbox{bhRule}{white}{\includegraphics[width=.309\textwidth]{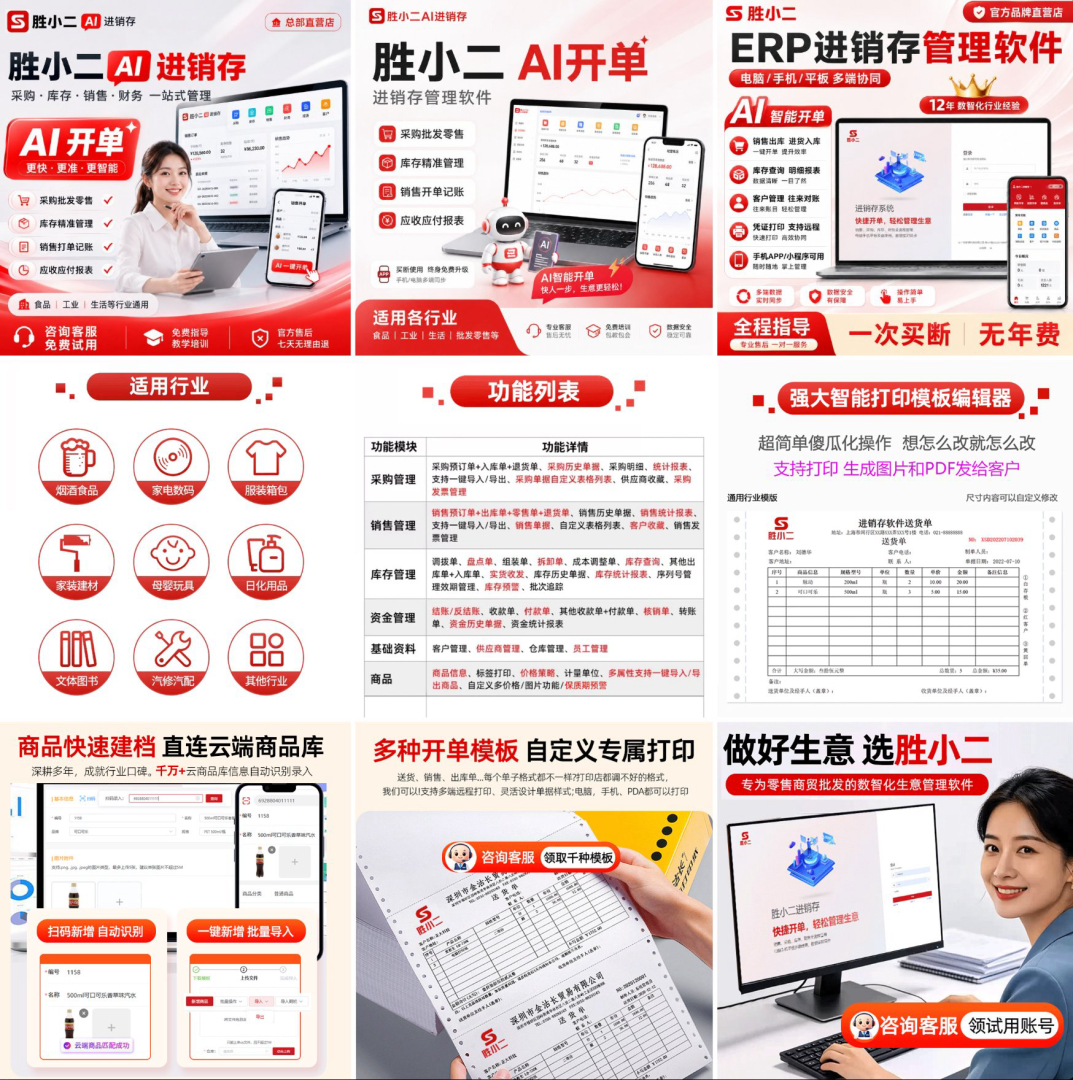}} &
\fcolorbox{bhRule}{white}{\includegraphics[width=.309\textwidth]{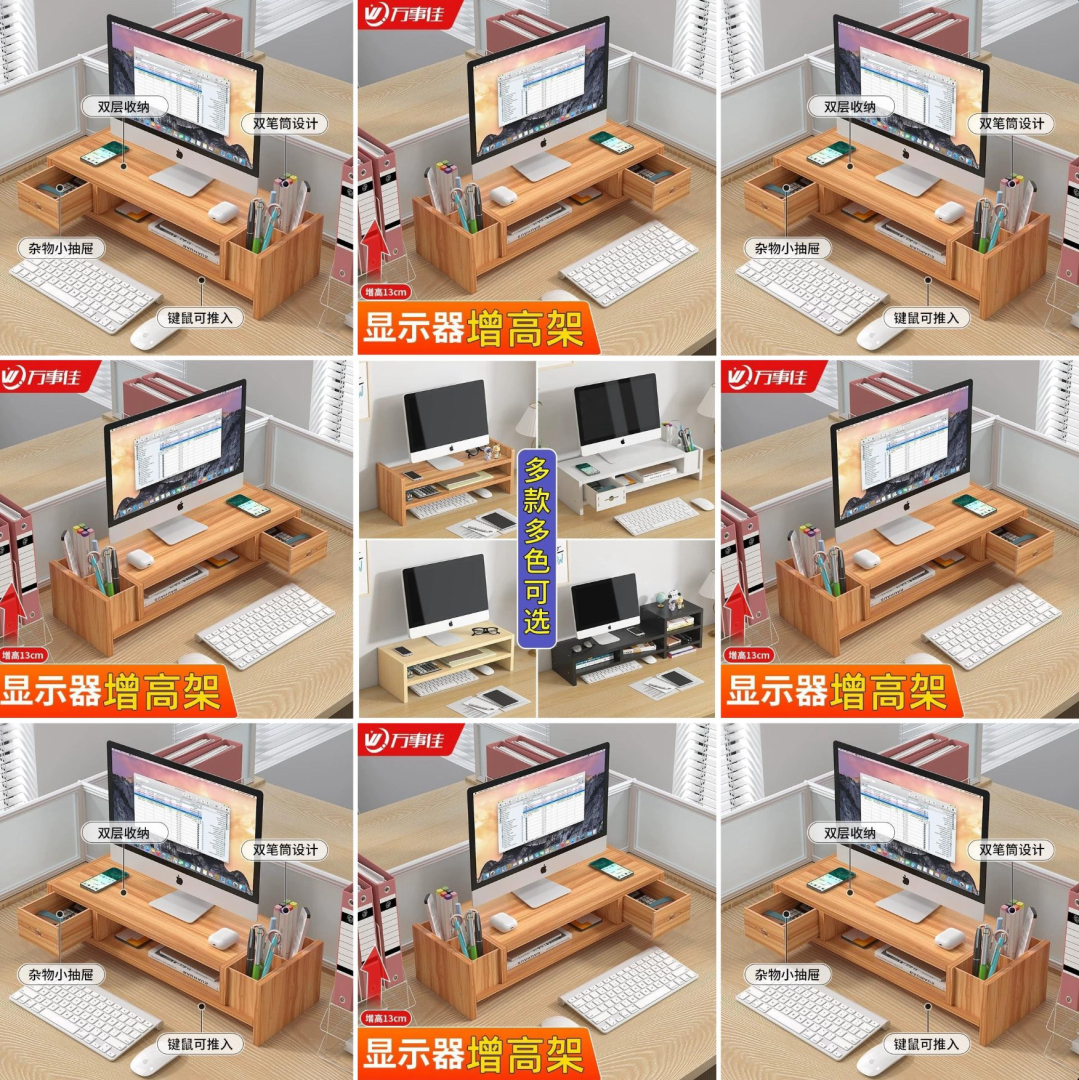}} &
\fcolorbox{bhRule}{white}{\includegraphics[width=.309\textwidth]{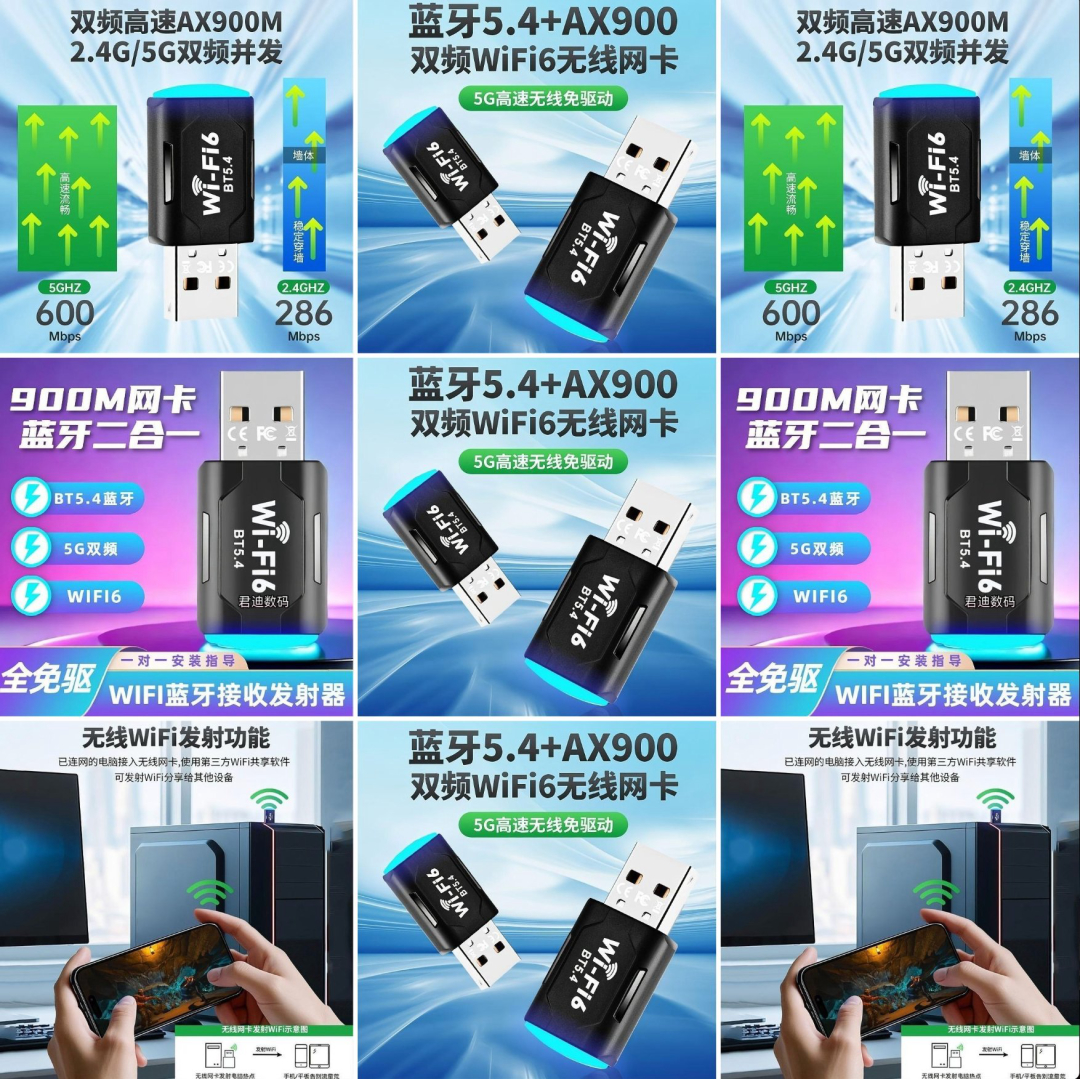}}\\[1pt]
{\footnotesize\sffamily\color{bhMuted}Inventory-management software} &
{\footnotesize\sffamily\color{bhMuted}Monitor stand} &
{\footnotesize\sffamily\color{bhMuted}Wireless network adapter}\\[5pt]
\multicolumn{3}{@{}l@{}}{\colorbox{bhTeal!9}{\makebox[.974\textwidth][l]{\strut\small\sffamily\bfseries\color{bhTeal}\enspace Generated grids for the same portable Wi-Fi product}}}\\[2pt]
\fcolorbox{bhRule}{white}{\includegraphics[width=.309\textwidth]{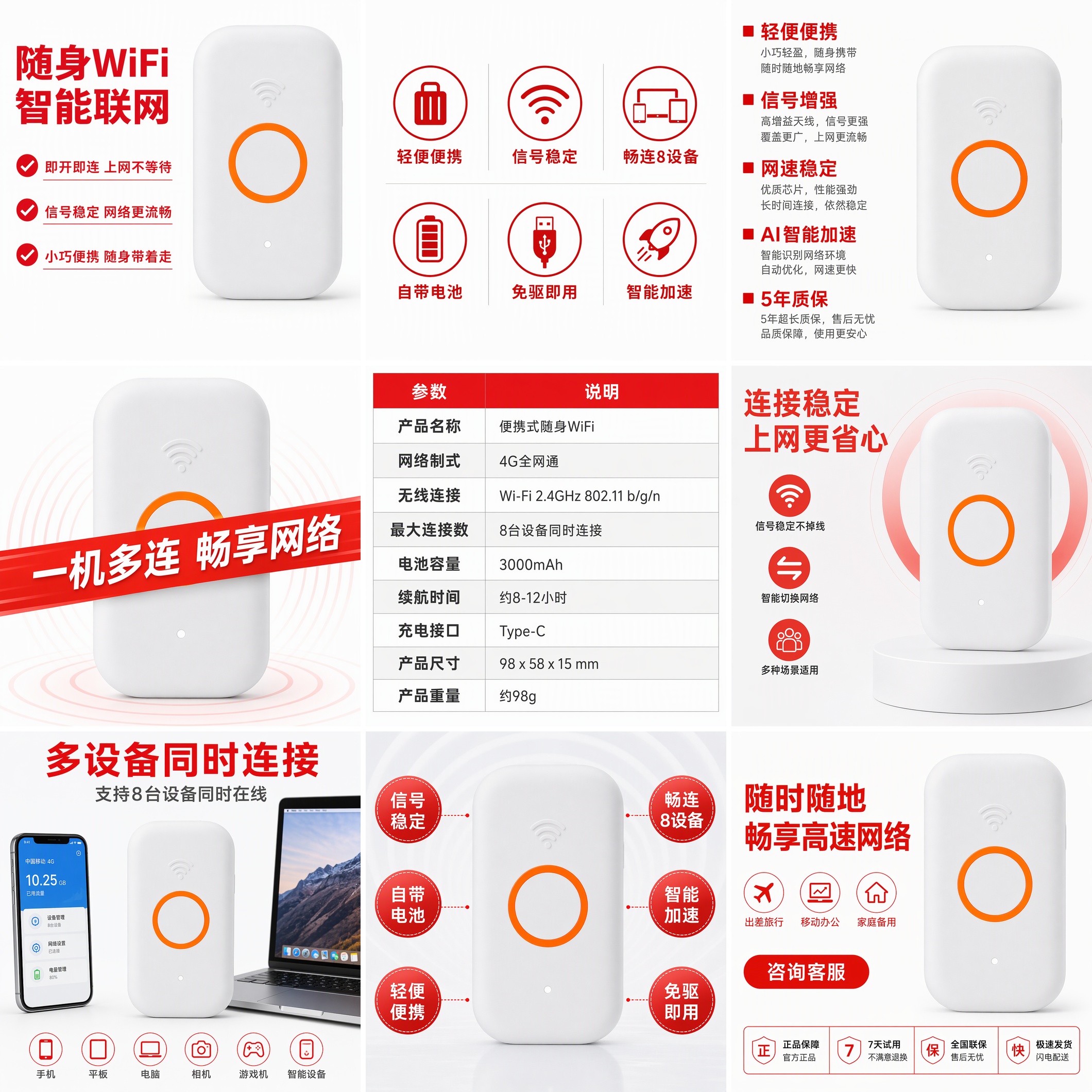}} &
\fcolorbox{bhRule}{white}{\includegraphics[width=.309\textwidth]{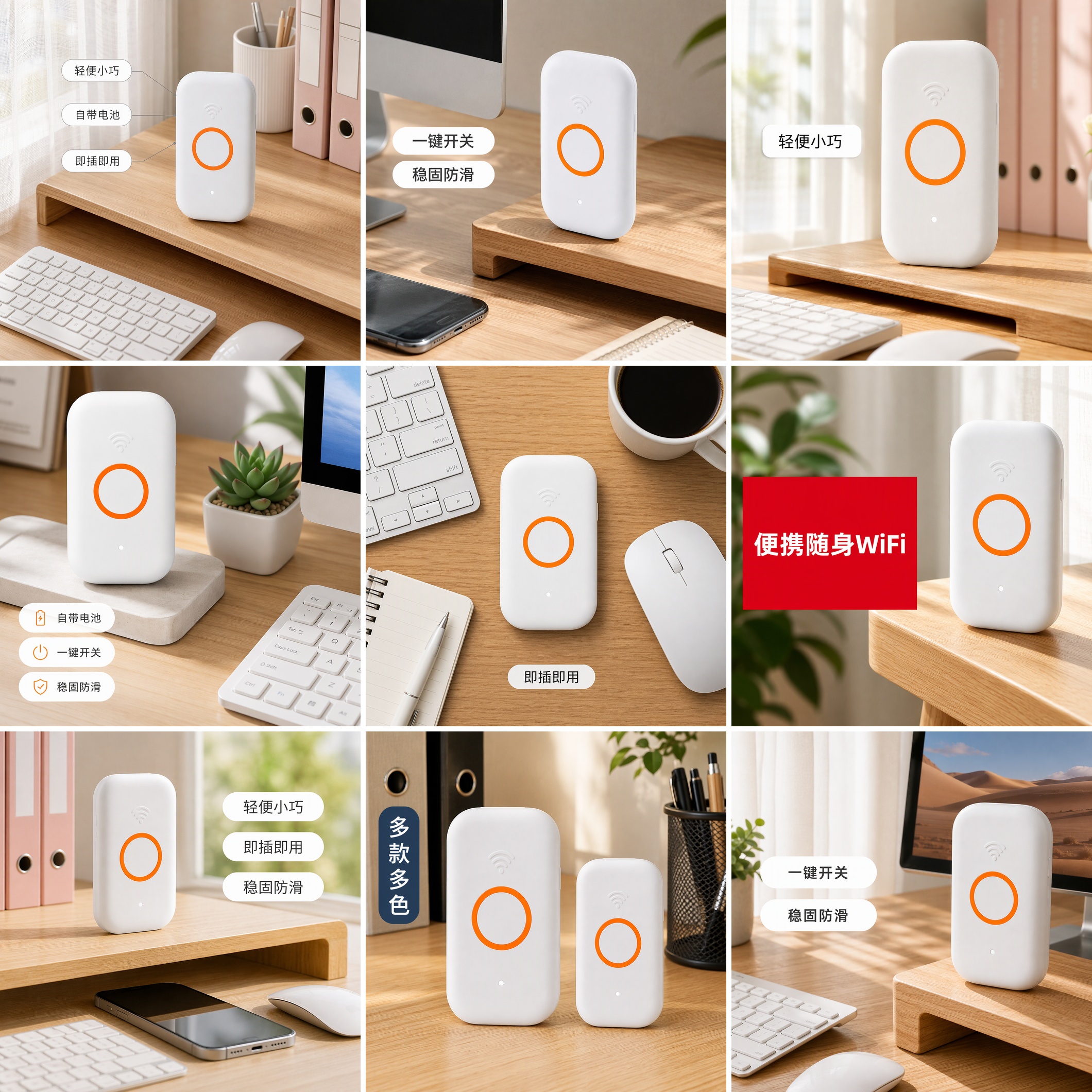}} &
\fcolorbox{bhRule}{white}{\includegraphics[width=.309\textwidth]{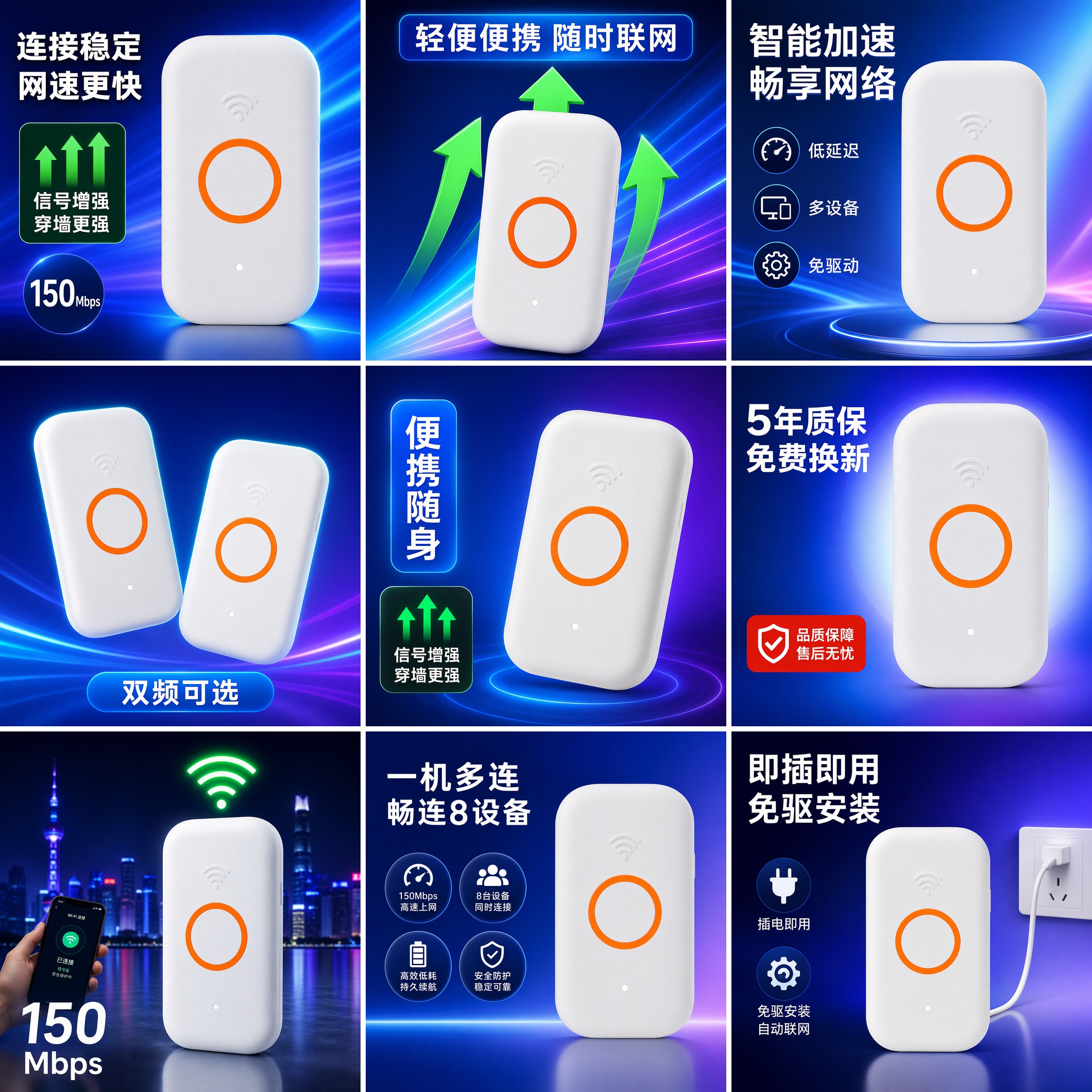}}
\end{tabular}
\caption{\textbf{What carries over from a reference?} Selected illustrative pairs. Each column pairs a historical reference (top) with a generated grid for the same portable Wi-Fi product (bottom); all six original images are scaled only for layout. The paired human review is reported in the main paper (Section~4.3).}
\label{fig:transfer-gallery}
\end{figure*}

\paragraph{A layout the renderer could not follow.}
In one validation pass, 64 of 277 plans named a group of panels through which one image should continue. Even when the prompt explicitly requested a single subject across adjacent panels, the frozen renderer tended to compose the panels separately. Cross-panel stitching was therefore disabled in both the renderer and the alignment judge: otherwise the judge could penalize a plan for a condition the renderer did not honor. The result is a limitation on the kinds of reference layouts that the agent can realize.

\paragraph{Rollout--trainer numerical agreement in vLLM.}
On NVIDIA H20 GPUs with vLLM 0.19.1 and Triton 3.6.0, we traced inconsistent rollout log probabilities to a Gated DeltaNet prefill kernel that returned different values on identical inputs. All three arms of the matched-budget comparison used the same workaround: the autotuner considered only configurations that passed a numerical check. In a two-step diagnostic, this reduced the sampled-token KL between rollout and trainer from $0.0562$ to $0.000382$ at the first step and from $0.0275$ to $0.000411$ at the second.

We tested the source-level repair separately on the original stack, with configuration screening disabled for both kernels. The repair applies $\beta$ to the accumulator after the reduction loop; the upstream vLLM \texttt{v0.36.0rc0} release candidate includes this change. Failing configurations fell from 12/27 to 0/27 at width 128 and from 18/27 to 0/27 at width 256. In a matched two-step RL test on eight H20 GPUs, rollout--trainer KL fell from $0.03448$ to $0.000360$ and from $0.02916$ to $0.000447$ (mean $0.0318\to0.000404$). Responses of at most two tokens fell from three to zero. The test measures rollout--trainer numerical agreement.

\paragraph{Service failures and malformed plans.}
Render or judge failures are recorded separately from malformed plans. A drop guard can skip the actor update when external services discard more than 30\% of trajectories; sequence-level rejection preserves intact action and plan masks. Logs record discarded trajectories and skipped updates, identifying which products still contribute; the outcomes of discarded trajectories are unobserved.

\newpage
\section{Following a Reference to the Finished Grid}
Figure~\ref{fig:transfer-gallery} shows what a reference choice can change with the target product held fixed. The software advertisement uses headlines, icon lists and a feature table; the corresponding Wi-Fi grid places a ring of icons around the device in one panel and lists its features beside it in another. The monitor-stand reference instead supplies a place to put the product: the device sits on a desk, without needing to acquire the stand's shelves. In the third pair the most visible link is color: the wireless adapter's blue--violet backgrounds recur behind the portable Wi-Fi device. The examples show transfer at the level of narrative structure, staging, and palette. The images illustrate planning and rendering together.

\paragraph{Paired selling-point review (main paper, Section~4.3).}
We selected 40 development and 200 test products by cycling through eligible categories. We excluded historical SFT and RL product IDs and screened for duplicate SKUs, primary-image paths, and exact or near-duplicate titles within category. Both conditions used the highest-scoring non-stop candidate when adding (ties by cluster identifier). We ranked development products by the rule score, breaking ties by a fixed product hash, and froze the cutoff that matched the policy's 39 additions. Without recalibration on the test set, the policy added on 187 products and the rule on 194.

On the test set, ten disagreements were policy stop/rule add and three were policy add/rule stop. One product in the former group failed both plan checks. For the 12 remaining pairs, presentation order and left/right placement were randomized; the review interface hid the method, reference choices and rewards. Reviewers judged each grid against its product's frozen list of draft selling points. Coverage is summarized per product across the three forms.

\clearpage
\twocolumn[{%
\section{Matched-Budget Comparison: Full Validation Series}
\label{sec:matched-series}
\begin{center}
\pgfplotsset{abc axis/.style={width=.46\textwidth,height=4.65cm,
  xmin=-1,xmax=52,xtick={0,10,20,30,40,50},xlabel={RL update},
  axis lines=left,axis line style={draw=bhMuted},tick align=outside,
  ticklabel style={font=\footnotesize\sffamily,text=bhMuted},
  label style={font=\small\sffamily},ymajorgrids,grid style={draw=bhRule!55}}}
\begin{tikzpicture}
\begin{axis}[abc axis,ymin=.01,ymax=.081,ytick={.02,.04,.06,.08},
  yticklabel style={/pgf/number format/fixed,/pgf/number format/fixed zerofill,/pgf/number format/precision=2},
  scaled y ticks=false,ylabel={Mean offline return},legend style={at={(.02,.98)},anchor=north west,
    draw=none,fill=white,font=\footnotesize\sffamily,cells={anchor=west}}]
\addplot[bhBlue,semithick,mark=square*,mark size=1.35pt]
  coordinates {(0,.01985) (10,.03045) (20,.02912) (30,.04217) (40,.05766) (50,.05294)};
\addlegendentry{A: GRPO}
\addplot[bhOchre,semithick,densely dashed,mark=o,mark size=1.9pt]
  coordinates {(0,.02709) (10,.02495) (20,.02395) (30,.03720) (40,.05037) (50,.07212)};
\addlegendentry{B: $5\times$ action weight}
\addplot[bhTeal,semithick,mark=triangle*,mark size=1.9pt]
  coordinates {(0,.01853) (10,.01807) (20,.03343) (30,.04651) (40,.05536) (50,.05728)};
\addlegendentry{C: DC-GRPO}
\end{axis}
\end{tikzpicture}\hfill
\begin{tikzpicture}
\begin{axis}[abc axis,ymin=-3,ymax=65,ytick={0,20,40,60},
  ylabel={Products stopping on turn two}]
\addplot[bhBlue,semithick,mark=square*,mark size=1.35pt]
  coordinates {(0,2) (10,0) (20,0) (30,0) (40,0) (50,0)};
\addplot[bhOchre,semithick,densely dashed,mark=o,mark size=2.3pt]
  coordinates {(0,2) (10,0) (20,0) (30,0) (40,0) (50,0)};
\addplot[bhTeal,semithick,mark=triangle*,mark size=1.9pt]
  coordinates {(0,1) (10,0) (20,1) (30,59) (40,58) (50,47)};
\end{axis}
\end{tikzpicture}
\captionsetup{hypcap=false}

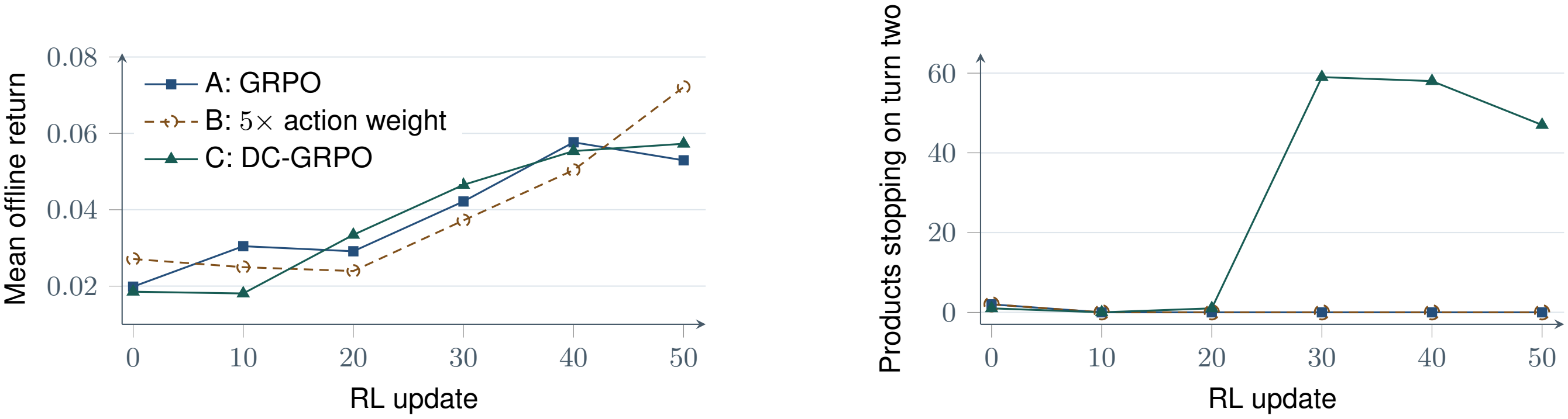
\captionof{figure}{All six checkpoints of the matched comparison. Left: composite return, including failures. Right: greedy stops (A and B overlap). Lines connect observed checkpoints.}
\label{fig:abc}
\end{center}
}]
A samples independently with GRPO; B uses the same sampling scheme with fivefold action-advantage weighting; C uses DC-GRPO without panel credit. B and C share a software build; A uses an earlier build. All three schedule 16 products with eight trajectories each per update. The actor uses a learning rate of $10^{-6}$, one PPO epoch per batch, a token-ratio clip of 0.2, a gradient-norm cap of 1.0 and a KL coefficient of 0.005. Independent training draws use temperature 1. The curves start from the same SFT weights evaluated separately in each launch; all checkpoints decode the same 279 products greedily, without forced actions. The SFT split includes 273 training products (also in RL training) and 25 validation products (also in RL validation), with no product IDs crossing from training to validation.

\paragraph{Shared reward settings.}
Each selection can earn a retrieval-gain score (weight 0.05). At turn two a rule favors stopping when the target's recorded selling points are covered or adding a reference that covers new ones (weight 0.05); adding incurs an attribute-overlap penalty (weight 0.05). The terminal score rewards the whole-grid engagement proxy (0.20) and penalizes plan--image error (0.50), an extra reference (0.02), copying (0.50), structure and prompt-format violations (0.10 each), and missing slots, missing selling points and excess length (0.05 each). The plan--image error combines mean dissimilarity over judged panels with a penalty for distinct judge-flagged factual discrepancies, capped at 1. The extra-reference deduction is an explicit reward term. The terminal component is floored at $-0.4$ for a legal plan and set to $-0.5$ on a gate failure; the total also includes any recorded process scores. These weights apply to the matched comparison; the separate longitudinal run in Section~\ref{sec:longitudinal} uses a different reward setting.

\paragraph{Resume and endpoint comparisons.}
After an interrupted launch, C resumed from update 40. The resumed evaluation of that checkpoint returned 0.05536, whereas the pre-interruption evaluation returned 0.04778; the 0.00758 difference between the two evaluations of the same weights is of the same order as the C--A differences in the main table. We therefore report the resumed value and do not read return differences below this scale. At update 50, the C--A split was 98 higher, 80 tied ($|\Delta R|\leq0.02$), and 101 lower. On the 267 joint successes, subtracting the heuristic stopping term from the recorded returns changes the mean C--A difference from $-0.00063$ to $-0.00524$. This offline rescoring keeps the trained outputs fixed and computes return without the heuristic term.

\paragraph{Re-scoring individual panels.}
An archived VLM replay rates how well each rendered panel matches the corresponding text. On 263 products with all nine panels scored in both A and C (2,367 matched positions), the mean similarity is 91.63 for A and 90.89 for C on a 100-point scale. The paired difference, C minus A, is $-0.74$ points (95\% paired-product bootstrap $[-1.49,0.00015]$; 5,000 resamples, seed 20261212); the interval includes zero. This automated panel-similarity readout is separate from the training-time plan--image loss and the human review. All nine panels of a product stay together in each resample.

\paragraph{Audit of naturally sampled alternatives.}
At updates 41--50, C logged 160 groups: 83 constructed and 77 naturally sampled. All groups had eight recorded slots. The 77 natural groups match A by product and update; the comparison excludes C's forced groups. A had 592 valid, scored grid records out of 616 attempts (4 service and 20 other failures), and C had 586 (2 service and 28 other failures). In 48 groups both arms produced a pair differing in reference set, plan text and scored grid path; in 19 only A did, in five only C did, and in five neither did. On the 43 groups with all eight attempts valid in both arms, the corresponding totals are 39 for A and 33 for C.

\clearpage
\twocolumn[{%
\section{Longitudinal Check of the Integrated System}
\label{sec:longitudinal}
\noindent
\begin{minipage}[t]{.48\textwidth}
\vspace{0pt}
\centering
\begin{tikzpicture}
\begin{axis}[
 width=.98\columnwidth,height=4.65cm,
 xmin=40,xmax=515,ymin=.085,ymax=.233,
 xtick={50,160,280,400,500},ytick={.10,.14,.18,.22},
 xlabel={RL update},ylabel={Mean offline return},
 ticklabel style={font=\footnotesize\sffamily,text=bhMuted},
 yticklabel style={/pgf/number format/fixed,/pgf/number format/fixed zerofill,/pgf/number format/precision=2},
 label style={font=\small\sffamily,text=bhInk},
 axis line style={draw=bhMuted,line width=.6pt},
 tick style={draw=bhMuted,line width=.5pt},
 axis background/.style={fill=bhFog},
 axis lines=left,tick align=outside,ymajorgrids,grid style={draw=bhRule,line width=.4pt},
 clip=false]
\draw[bhTeal!70,line width=.65pt,densely dashed] (axis cs:280,.085)--(axis cs:280,.19664);
\addplot[bhBlue,line width=1.1pt,mark=*,mark size=1.1pt] coordinates {
 (50,.10237) (60,.10839) (80,.12049) (100,.11518) (120,.13022)
 (140,.14089) (160,.13863) (180,.14977) (200,.15544) (220,.16918)
 (240,.16758) (260,.18919) (280,.19664) (300,.19558) (320,.20103)
 (340,.20630) (360,.21048) (380,.21670) (400,.21501) (420,.21037)
 (440,.21347) (460,.20989) (480,.21825) (500,.21847)};
\addplot[only marks,mark=*,mark size=2.6pt,line width=1pt,draw=bhTeal,
  mark options={fill=white,draw=bhTeal}] coordinates {(50,.10237) (280,.19664)};
\node[anchor=north west,font=\footnotesize\sffamily\bfseries,text=bhTeal,
  fill=white,rounded corners=1.5pt,inner sep=2pt,xshift=4pt,yshift=-3pt] at (axis cs:50,.10237) {0.1024};
\node[anchor=south east,font=\footnotesize\sffamily\bfseries,text=bhTeal,
  fill=white,rounded corners=1.5pt,inner sep=2pt,xshift=-3pt,yshift=4pt] at (axis cs:280,.19664) {0.1966};
\end{axis}
\end{tikzpicture}

\captionsetup{hypcap=false}
\captionof{figure}{Mean offline return, including failures, across all 24 archived greedy evaluations of the resumed run. Rings mark the two paired checkpoints.}
\label{fig:curve}
\end{minipage}\hfill
\begin{minipage}[t]{.49\textwidth}
\vspace{0pt}
\centering\small
\begin{tabular}{@{}lrr@{}}
\toprule
Product or grid readout & Step 50 & Step 280\\
\midrule
Products evaluated & 279 & 279\\
Mean return, including failed rows & .10237 & .19664\\
Failures (service-flagged) & 7 (0) & 1 (0)\\
Products stopping on turn two & 10 & 73\\
Mean references selected & 1.964 & 1.738\\
\midrule
Whole-grid predictor, both successful & .49874 & .61982\\
Panel alignment error, both successful & .12993 & .08391\\
\bottomrule
\end{tabular}
\captionsetup{hypcap=false}
\captionof{table}{Two checkpoints of the same run. The last two rows use the same 272 products with scorable grids and no service errors at either checkpoint. Lower alignment error is better.}
\label{tab:long}
\end{minipage}\par\medskip
}]
\paragraph{Protocol.}
The integrated system starts from SFT and trains with DC-GRPO ($w=0.1$). Its model and optimizer were restored at update 50, and training continued to update 500. We compare updates 50 and 280 on the complete 279-product validation set using the run's recorded reward settings. This run includes a heuristic stopping term and uses reward weights that differ from those in Section~\ref{sec:matched-series}.

\paragraph{Checkpoint changes.}
Mean composite return increased by $0.09427$ between the paired checkpoints (Table~\ref{tab:long}; 95\% paired-product bootstrap interval $[0.08253,0.10696]$; 5,000 resamples, seed 20261211). With $|\Delta R|\leq0.02$ counted as a tie, 233 products improved, 31 tied, and 15 worsened. All 279 products contribute their recorded returns, including failures: six went from failure to success, none switched back, and one failed at both checkpoints. Mean return increased by $0.08317$ on the 272 joint successes, confirming that the gain appears among products successful at both checkpoints. The unordered reference set changed in 257 of 279 products. Mean return reached 0.21847 at update 500 (Figure~\ref{fig:curve}).

\paragraph{Scope.}
The run shows that the full pipeline sustains training to update 500. The paired interval captures product-to-product variation within this run. Composite return and whole-grid predictor scores are offline readouts. The analysis follows a single integrated training run from update 50 to 500.
\end{document}